\newif\ifanon
\ifdefined\ANONBUILD\anontrue\else\anonfalse\fi
\documentclass[10pt,twocolumn,letterpaper]{article}
\ifanon\usepackage[review]{cvpr}\else\usepackage[final]{cvpr}\fi
\usepackage[T1]{fontenc}
\usepackage{tgtermes}
\usepackage{tgheros}
\usepackage{graphicx}
\usepackage{booktabs}
\usepackage{multirow}
\usepackage{amsmath,amssymb}
\usepackage{xcolor}
\usepackage{colortbl}
\usepackage{tabularx}
\usepackage{microtype}
\usepackage{xspace}
\usepackage{placeins}
\usepackage{capt-of}
\usepackage{tikz}
\usetikzlibrary{positioning,calc}
\newcommand{\teacher}{BADAS-3.0\xspace}
\newcommand{\edge}{BADAS-3-Edge\xspace}
\newcommand{\nx}{\ifanon In-house\else Nexar\fi\xspace}
\newcommand{\nxl}{\ifanon in-house\else Nexar\fi\xspace}
\newcommand{\wm}{\ifanon WM\else NWM\fi\xspace}
\newcommand{\wmfull}{\ifanon a self-supervised driving world model (WM)\else the Nexar World Model (NWM)~\cite{nwm}, a self-supervised driving world model\fi\xspace}
\newcommand{\wmdata}{\ifanon 20 million dashcam videos\else 20 million Nexar dashcam videos\fi\xspace}
\newcommand{\pathmodel}{\ifanon the path model\else MotionStream\fi\xspace}
\newcommand{\Pathmodel}{\ifanon path model\else MotionStream\fi\xspace}
\newcommand{\camdev}{\ifanon a production dashcam\else one Link dashcam\fi\xspace}
\newcommand{\citeteacher}{\ifanon\cite{anonteacher}\else\cite{badas3}\fi\xspace}
\newcommand{\citebtwo}{\ifanon\cite{anonbadas2}\else\cite{badas2}\fi\xspace}
\newcommand{\citekaggle}{\ifanon\cite{anonkaggle}\else\cite{nexardataset}\fi\xspace}

\definecolor{cvprblue}{rgb}{0.21,0.49,0.74}
\definecolor{studrow}{HTML}{EAF2FA}\newcommand{\srow}{\rowcolor{studrow}}
\usepackage[breaklinks,colorlinks,allcolors=cvprblue]{hyperref}
\def\paperID{*****}
\def\confName{CVPR Workshop}
\def\confYear{2027}
\title{BADAS-3-Edge: A Driving World Model That Runs on the Dashcam}
\ifanon\author{Anonymous}\else\author{Roni Goldshmidt \quad Yossi Kindi \quad Hamish Scott \quad Lorenzo Niccolini\\ Empiric Earth}\fi
\begin{document}
\raggedbottom
\twocolumn[{%
\renewcommand\twocolumn[1][]{#1}%
\maketitle
\vspace{-1.6em}
\begin{center}
\includegraphics[width=\textwidth]{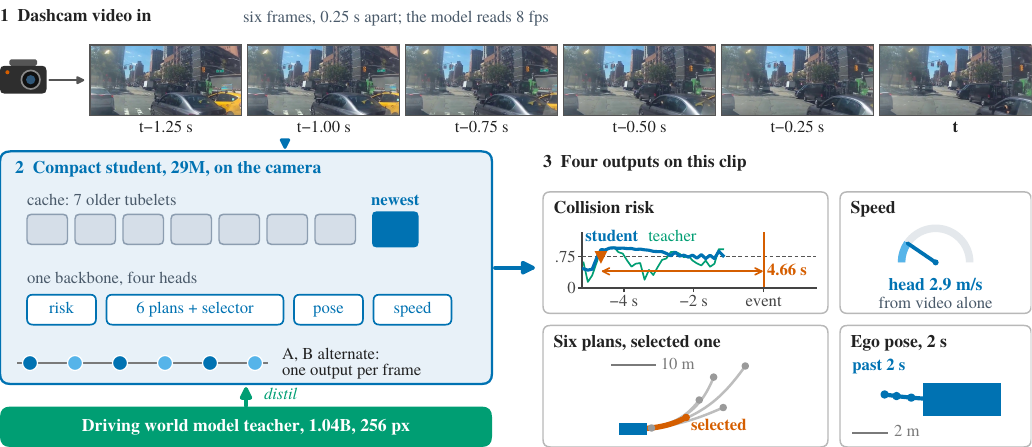}
\captionof{figure}{\textbf{A large driving world model teaches a compact student that streams on a dashcam.} (1) Six frames, 0.25~s apart, of a crash clip from the public challenge test split; the model reads 8~fps. (2) At each 125~ms tick a stream embeds only its newest tubelet (64 tokens) and attends to the cached keys and values of its seven older ones; two streams give one output per frame. The 29.1M student starts from the world model of the 1.04B teacher and is distilled from it. (3) The deployed student's outputs on this clip: the cached stream's risk with the teacher's, alerting 4.66~s before the event (teacher 2.66~s); the six 4-s plans, the selected one in orange; the 2-s pose path; the speed head, 2.9~m/s, from video alone.}\label{fig:arch}
\end{center}
\vspace{0.4em}
}]
\begin{abstract}
Driving world models learn rich representations of how scenes evolve, and models built on them can anticipate collisions, predict future trajectories and estimate ego-motion from a single dashcam. Their size, input resolution and per-frame window recomputation, however, put them far beyond the inexpensive processors inside production dashcams. We present \edge, a 29M-parameter causal video transformer that carries all four outputs of the 1.04B-parameter \teacher model (collision risk, six candidate trajectories with a selector, ego pose and speed) onto a dashcam with a 1~GB NPU. The student is initialised from an in-domain driving world model and distilled from the teacher. A key-value cache and two phase-shifted, weight-shared streams replace the window recomputation and give one output per frame at 8~Hz; over an hour of sustained operation on the camera no step exceeded the frame period. The student ranks collision risk within a few hundredths of AP of models ten to thirty-six times larger, and selecting one of its candidate plans, rather than averaging them, doubles the number of reconstructed real crashes it passes. Controlled studies show that the in-domain world-model prior matters as much as depth for a model this small, and that training through the cache recovers most of the trajectory accuracy that a window-trained model loses when it streams. The student is offered as a hosted model.
\end{abstract}

\section{Introduction}
Driving world models trained on large collections of dashcam video learn how traffic scenes evolve: where other road users are heading, how the ego vehicle moves, and when a situation turns dangerous. \teacher \citeteacher builds on such a model. From two seconds of video from a single dashcam it predicts collision risk, six candidate future trajectories with a selector that picks one, the ego pose over the window and the current speed, all from one backbone.

These capabilities matter most on the dashcam itself, where a warning is useful only if it arrives within the frame period. The device is much smaller than the model. \teacher has 1.04B parameters, reads 256~px frames and recomputes a 16-frame window for every output, while a production dashcam offers a small NPU, 1~GB of memory and 125~ms between frames at 8~fps. This paper asks whether the capabilities of a large driving world model can be transferred to such a device, with all four outputs from one forward pass at the frame rate.

Our answer is \edge, a 29.1M-parameter causal ViT-S that reads 128~px frames. It is built on the same self-supervised driving world model as the teacher, pre-trained on \wmdata: its trunk starts from that model's ViT-S variant and is then distilled from the teacher's outputs and internal representations. Even this small model needs 185.4~ms to recompute its window on the camera NPU, so it streams instead: it keeps the keys and values of past tubelets and processes only the newest one, and two weight-shared streams offset by one frame restore one output per frame (Fig.~\ref{fig:arch}).

The paper makes three contributions.
\begin{itemize}\setlength{\itemsep}{1pt}\setlength{\parskip}{0pt}
\item \textbf{Transfer.} We show that a large driving world model can be distilled into a compact multi-task student that keeps its collision, trajectory, pose and speed outputs and runs on an inexpensive dashcam NPU.
\item \textbf{Streaming.} We make the student real-time with a causal architecture, a key-value cache and two phase-shifted streams, and we train it in the regime in which it is deployed so that the cache is part of what the model learns.
\item \textbf{Understanding.} Through controlled studies at a matched budget, we measure how in-domain world-model pre-training, distillation and architecture determine quality under a strict compute limit.
\end{itemize}

On the camera, the student produces an output every 125~ms; over an hour of sustained operation the median step took 80.8~ms and none exceeded the frame period, with the whole board drawing about 2.9~W. Its collision ranking is within a few hundredths of AP of the teacher and BADAS-2.0, and within about one hundredth of BADAS-2.0-Flash-Lite, a smaller risk-only model that needs 1.6~s per window on the same camera. From one camera and a speed scalar, its selected trajectory has a lower error than constant-velocity and constant-turn-rate extrapolation on each of the four test sets, and on 100 reconstructed real crashes the plan its selector picks passes 42, against 21 for the average of its own candidates. Where the student's weights start matters as much as its depth: at a matched budget, the in-domain world model is ahead of the four public image and video initialisations we compared, and its lead over ImageNet weights is about the gain from four to twelve layers. The student is offered as a hosted model, and its weights are not released.

\section{Related work}
\textbf{Streaming video models.} Online video models keep a compressed past instead of recomputing a window. LSTR \cite{lstr} pairs a long memory of compressed features with a short recent window, TeSTra \cite{testra} replaces the long memory with a temporal smoothing kernel, MeMViT \cite{memvit} caches the keys and values of earlier clips without gradient, and MoViNets \cite{movinet} use stream buffers in a causal CNN. Our cache is closest to key-value caching in streaming language models \cite{streamingllm}: it holds the keys and values of the seven older tubelets, each computed under its own causal history. What is specific to our setting is the frame-period budget, the phase-shifted streams that restore one output per frame when a tubelet spans two frames, and training with the cache in the loop.

\textbf{Collision anticipation and compact students.} Dashcam collision anticipation on DAD, DoTA and DADA-2000 has been approached with object-graph and recurrent models \cite{dsta,ustring,movad}. BADAS-2.0 \citebtwo distilled its ViT-L into the Flash and Flash-Lite students for the same task; they are our closest size references. The teacher builds on a V-JEPA-style world model \cite{vjepa2}. Our tubelets follow \cite{vivit,videomaev2}, the ViT-S \cite{vit} student is compared with public initialisations \cite{videomae,dino,dinov2}, distillation combines output matching \cite{hinton2015distilling} with a CKA term \cite{cka}, and the streaming CNN baseline is built on MobileNetV3 \cite{mobilenetv3}.

\section{From a world model to a dashcam}\label{sec:method}
\subsection{What the student keeps}
The student keeps the teacher's interface: four outputs from one pass. The risk head pools the trunk tokens with attention and keeps a memory of its last 8 ticks, which at one stream's 4~Hz covers the 2~s of stream time before the window. The trajectory head emits six candidates of 64 points over 6.4~s, each parameterised as acceleration and curvature controls rolled out at a speed. It ranks them twice: its own linear classifier gives the head's pick, and a K-way selector, a small classifier that also reads the risk head's logit and readout, gives the pick the car would drive. Letting the selector see the risk estimate is a deliberate choice: the plan should become cautious when the scene does. A pose head reads the ego pose over the window and a speed head the current speed. Trunk and heads hold 29.1M parameters, 36$\times$ fewer than the teacher. A separate 8.7M-parameter model, \pathmodel, runs on the CPU at 2~Hz and assembles a long-horizon ego path from the pose read-outs.

\subsection{The student}
Frames at 8~fps are area-resized to $128{\times}128$ and grouped into tubelets of $m{=}2$ frames, each giving 64 patches of $16{\times}16$ pixels embedded to width 384. A causal ViT-S of 12 layers (6 heads, rotary position embeddings) attends within an 8-tubelet, 512-token window. The resolution and the two-frame tubelets set the token budget, and causality is what makes caching possible: a token never attends to the future, so its keys and values stay valid as new tubelets arrive. The trunk is initialised from the ViT-S variant of \wmfull, pre-trained on \wmdata. Section~\ref{sec:init} shows that this choice matters as much as the student's depth.

\subsection{Distillation}\label{sec:distill}
The teacher runs once over the 221\,572 streams of the training corpus (\nxl 166\,238 originals, NVIDIA PhysicalAI 39\,049, 196 reconstruction videos and 16\,089 streams carried over from the first corpus version; 5.84M training ticks) at its own 256~px. For each window it stores the risk logit and attention readout, the six trajectory candidates with their ranking, the pose and speed outputs, and the pooled tokens. The student reads the same frames at 128~px. Risk is trained with binary cross-entropy to labels and to the teacher's probability, $(1-\lambda)\,\mathrm{BCE}(z,y)+\lambda\,\mathrm{BCE}(z,p_T)$ with $\lambda{=}0.7$. Trajectory, control, log-speed and backward pose outputs use Huber losses, and the candidate ranking a KL term to the teacher's. Ground truth replaces the teacher where a label exists, and teacher terms are masked where ground truth shows a confident teacher error. A representation term maps the student's readouts and pooled tokens into the teacher's spaces, matches the risk attention map, and aligns token similarity by $1-\mathrm{CKA}$ at the trunk output and blocks 2, 5 and 8.

Training proceeds in stages: a representation-only phase, joint distillation, short refinement stages (soft teacher risk targets, teacher speed and pose targets, the NPU's sigmoid form of GELU, a sequence pass through the cache), a refit of the heads on the frozen trunk, and finally the deployed-regime stages of Sec.~\ref{sec:stream}. About 259\,000 trunk steps lie on this path (stage table: Appendix~\ref{app:recipe}).

\subsection{Making it stream}\label{sec:stream}
Recomputing the 512-token window costs 14.04 GMACs and 185.4~ms on the camera NPU, well over the 125~ms frame period. The student therefore keeps the keys and values of the 7 older tubelets and computes only the 64 tokens of the newest one against the 448 cached ones, 2.35 GMACs per step. A cache holds 8.3~MB at 16 bits.

The cache creates a rate problem. A stream can only complete a tubelet every $m$ frames, so one stream yields $f/m = 4$~Hz at $f{=}8$~fps, half the frame rate. One-frame tubelets would avoid this but double the tokens and miss the budget (Sec.~\ref{sec:arch}). Instead, two streams offset by one frame give $r = P\,\frac{f}{m} = 2\cdot\frac{8}{2} = 8~\mathrm{Hz}$, one output per frame (Fig.~\ref{fig:arch}). The streams share weights and keep their own cache and risk memory, and each 125~ms tick runs one step of one stream.

A stream is not identical to a window recompute: a cached key was computed under its own causal history, which reaches further back than the current window. A model trained only on windows therefore meets inputs at deployment that it never saw in training (Sec.~\ref{sec:streamlearn}). The recipe ends with three deployed-regime stages of 3\,000 steps that train the whole model with the cache carried across ticks in the two-stream layout and the risk memory in place, on labelled \nxl video, with all four heads also distilled from the fixed head-refit model. The final weights are the mean of the last stage's step-2\,500 and step-3\,000 checkpoints, a read-out fixed before the runs.

\subsection{Speed at deployment}\label{sec:inputs}
The camera has GPS and an IMU, so the current ego speed is available at every step. In the primary configuration the trajectory roll-out and the pose read-out use that one scalar, and the student's own speed head serves as the vision-only fallback. On the benchmarks the scalar is the finite difference of the last two ground-truth poses at the anchor (on DCA-Bench, the reconstruction's ego speed at the cut). The feed does not need to be precise: with 0.1~m/s of Gaussian noise the selected-path error rises by at most 0.03~m, and the GPS/IMU configuration stays ahead of the camera speed head on every set up to 0.5~m/s of noise and 1.0~s of staleness (Table~\ref{tab:perturb}, Appendix~\ref{app:traj}).

\section{Evaluation setting}\label{sec:protocol}
Training and test data are fully separated: every evaluation video is excluded from the training corpus by id and by a perceptual hash of every training frame, and the world model's pre-training corpus excludes all evaluation footage (Appendix~\ref{app:protocol}).

\textbf{Collision risk.} We follow the \teacher benchmark protocol and its official scorer on the full test sets. Kaggle \citekaggle is the test split of a public collision challenge, 1\,344 clips with 672 positives; the long-tail set has 884 clips, 435 positive, in ten scenario groups. DAD \cite{dad}, DoTA \cite{dota} and DADA-2000 \cite{dada2000} are reported in the appendix. We report clip-level AUROC and AP, the competition's mAP@TTA (mean AP over the 0.5, 1.0 and 1.5~s lead-time groups), and mTTA, the mean time from the first sustained alert at the protocol's 0.75 threshold to the event, together with the fraction of positives that receive such an alert. The student is scored in two forms: the \emph{whole window}, a cold 16-frame pass, and the \emph{cached stream}, the two-stream output that runs on the camera. Intervals are 95\% paired clip-level bootstraps.

\textbf{Trajectory, speed and pose.} We use the manifests of the \teacher benchmark: nuScenes \cite{nuscenes}, Argoverse~2 \cite{av2} Sensor and TbV, Waymo Open \cite{wod}, PhysicalAI \cite{physicalai} gold-eval-644 and chunk99, two \nxl sets, KITTI \cite{kitti} and NVIDIA-native. A window is the 2~s of front video ending at the anchor, scored against the 64 ground-truth waypoints of the next 6.4~s. chunk99 was the development set of the recipe and is marked $\dagger$.

\textbf{On the camera.} Latencies are fp16 RKNN graphs on \camdev (Rockchip RV1126B, 1~GB): medians over 320 to 330-s runs and, for the deployed model, one hour.

\section{Results}\label{sec:results}
\subsection{Collision risk}\label{sec:risk}
\begin{table}[t]
\centering\scriptsize
\caption{\textbf{Collision risk.} Benchmark protocol and official scorer. Kaggle: single-window mAP@TTA (the competition metric, official last window) and sliding-window AP; long tail: clip-level AP, mTTA (s) and the fraction of positives alerted (alert.). \teacher is the teacher. Student rows shaded: window, the cold 16-frame pass; stream, the cached two-stream output that runs on the camera. Intervals, AUROC and the 8~fps-grid column: Table~\ref{tab:riskfull}. $^{a}$Scored at the last window of the stream's own 8~fps grid (Appendix~\ref{app:risk}).}\label{tab:risk}
\setlength{\tabcolsep}{3pt}
\begin{tabularx}{\columnwidth}{@{}Xrccccc@{}}
\toprule
 & & \multicolumn{2}{c}{Kaggle} & \multicolumn{3}{c}{long tail}\\
\cmidrule(lr){3-4}\cmidrule(l){5-7}
model & size & mAP@TTA & AP & AP & mTTA & alert.\\\midrule
\teacher & 1.04B & \textbf{0.949} & \textbf{0.898} & \textbf{0.995} & \textbf{1.51} & \textbf{0.97}\\
BADAS-2.0 \citebtwo & 300M & 0.940 & 0.885 & 0.994 & 1.31 & 0.91\\
\quad Flash & 86M & 0.941 & 0.887 & 0.990 & 1.42 & 0.90\\
\quad Flash-Lite & 22M & 0.933 & 0.876 & 0.984 & 1.46 & 0.86\\
BADAS-1.0 & 300M & 0.925 & 0.871 & 0.960 & 1.43 & 0.86\\
Cosmos-R2, tuned & 2B & 0.889 & 0.778 & 0.941 & 1.10 & 0.49\\\midrule
\srow \edge, window & 29.1M & 0.933 & 0.889 & 0.981 & 1.18 & 0.88\\
\srow \edge, stream & 29.1M & 0.901$^{a}$ & 0.868 & 0.975 & 0.88 & 0.77\\
\bottomrule
\end{tabularx}
\end{table}

\begin{figure*}[t]
\centering
\includegraphics[width=\textwidth]{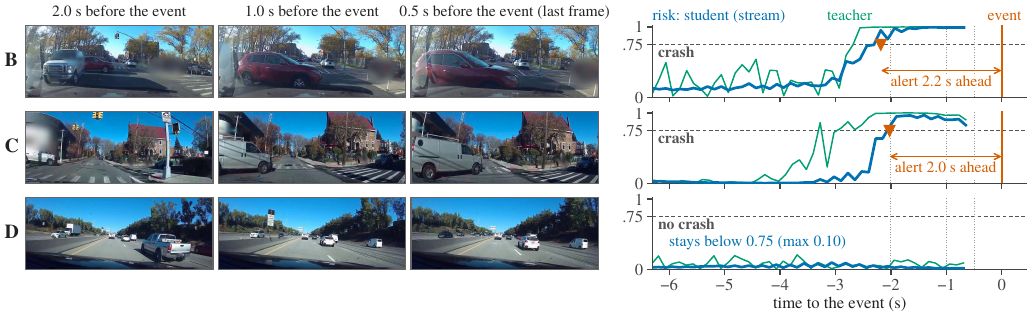}
\caption{\textbf{The streaming student anticipates collisions.} Three clips of the public challenge test split, frames 2.0, 1.0 and 0.5~s before the event (the last frame of the clip; the event time is the benchmark's, the clip end plus its 0.5~s lead), beside the cached stream's risk (blue; the camera output, Table~\ref{tab:risk}, stream) and the teacher's (teal). Under the official scorer's rule the sustained alert at 0.75 starts 2.2~s (B) and 2.0~s (C) before the event. D has no crash: a pickup passes close on the right and the stream peaks at 0.10 (time to the same reference point).}\label{fig:anticip}
\end{figure*}

Table~\ref{tab:risk} shows that the student keeps most of the teacher's ability to rank dangerous clips. Its whole-window pass reaches a single-window mAP@TTA of 0.933, equal to Flash-Lite and 0.016 below the teacher. The cached stream, the output that actually runs on the camera, is 0.017 to 0.030 AP below the teacher and BADAS-2.0 on Kaggle and the long tail, and within about one hundredth of Flash-Lite (0.008 AP on Kaggle, an interval that includes zero, and 0.009 on the long tail). On DoTA and DADA-2000 the teacher, the BADAS-2.0 models and both student read-outs are all above 0.99 AP. Paired differences and the small sets are in Appendix~\ref{app:risk}; Fig.~\ref{fig:anticip} shows the stream on three test clips.

Where the small, streaming model pays is the alert. On the long tail the teacher raises a sustained alert on 423 of the 435 positives, 1.51~s before the event on average. The student's whole-window pass alerts on 382 positives and 0.34~s later (paired), and the cached stream on 336, another 0.29~s later, at an mTTA of 0.88~s. The loss of lead time thus splits roughly evenly between the smaller model and the cache, while ranking quality barely moves between window pass and stream (0.006 long-tail AP). The cache mainly delays and thins the alerts; the ranking of positives against negatives changes little. Recovering that lead time is the clearest target for future work on the streaming student.

Flash-Lite \citebtwo alerts earlier than the stream (1.46~s, 0.86 alerted), but as a 22M-parameter ViT-S at 256~px over 2\,048 tokens it takes 1.6~s per window on the camera NPU; like the teacher, which does not fit on the camera, it is an offline reference.

\subsection{Trajectory, speed and ego pose}\label{sec:traj}
\begin{table}[t]
\centering\scriptsize
\caption{\textbf{Trajectory error at 6.4~s} (m, lower is better): best-of-six minADE6 / selected path, with the GPS/IMU speed. The student and teacher read one front camera and a speed scalar; the planners four or six cameras and a 1.6-s ground-truth pose history (Table~\ref{tab:fair}). gold-eval-644 is the planners' native rig; on the other sets their front cameras are mapped into the planners' slots. Alpamayo R1 and 1.5: 10B parameters; A2S: 34B. CTRV: constant turn rate and velocity at the GPS/IMU speed and yaw rate. Camera-speed rows, constant velocity and the development set: Table~\ref{tab:trajfull}.}\label{tab:traj}
\setlength{\tabcolsep}{2pt}
\begin{tabularx}{\columnwidth}{@{}Xcccc@{}}
\toprule
 & native rig & \multicolumn{3}{c}{out of rig}\\
\cmidrule(lr){2-2}\cmidrule(l){3-5}
 & gold-eval-644 & nuScenes & Argoverse~2 & Waymo\\\midrule
\srow \edge & 1.26\,/\,3.50 & 1.14\,/\,2.92 & 1.22\,/\,3.03 & 1.01\,/\,2.96\\
\teacher & \textbf{0.93}\,/\,2.70 & \textbf{0.90}\,/\,\textbf{2.62} & \textbf{1.01}\,/\,\textbf{2.87} & \textbf{1.00}\,/\,2.73\\
Alpamayo R1 & 1.03\,/\,2.30 & 2.14\,/\,4.78 & 2.16\,/\,4.92 & 1.69\,/\,3.11\\
Alpamayo 1.5 & 0.95\,/\,\textbf{2.08} & 2.12\,/\,4.40 & 2.29\,/\,4.37 & 1.44\,/\,\textbf{2.54}\\
A2S & 0.96\,/\,2.29 & 2.35\,/\,5.04 & 1.98\,/\,4.50 & 1.41\,/\,2.72\\\midrule
CTRV & --\,/\,6.23 & --\,/\,3.54 & --\,/\,4.12 & --\,/\,3.31\\
\bottomrule
\end{tabularx}
\end{table}

Table~\ref{tab:traj} compares the student with the teacher, three Alpamayo planners \cite{alpamayor1,alpamayocards} and kinematic baselines. With the GPS/IMU speed, the student's best-of-six error is 1.01 to 1.26~m on the four test sets and its selected path 2.92 to 3.50~m, 0.16 to 0.80~m behind the teacher. With either speed input its selected path has a lower error than constant velocity and constant turn rate on every set of Table~\ref{tab:trajfull}. The speed input matters: with its own speed head the student's selected path is 0.87 to 3.87~m worse, the cost of getting the speed scale wrong.

The Alpamayo planners see much more than the student: four or six cameras at $320{\times}576$ and a 1.6-s ground-truth history of 16 ego poses, against one front camera at 128~px and a speed scalar (Table~\ref{tab:fair}). On gold-eval-644, their native rig, they are ahead of the student by 1.20 to 1.42~m on the selected path and 0.23 to 0.31~m on best-of-six; Alpamayo was not trained on gold-eval-644. Outside their rig the picture reverses. On nuScenes and Argoverse~2, with the front cameras mapped into their slots, the student's selected path is 1.35 to 2.11~m more accurate than all three planners, with paired intervals that exclude zero. On Waymo Alpamayo 1.5 is ahead by 0.42~m [0.06, 0.78] and the other two are level. We report each rig separately; harness controls are in Appendix~\ref{app:traj}.

\textbf{Speed and pose.}\label{sec:pose} The speed head is a usable metric estimator from 128~px video: its error is lower than that of the monocular odometry baseline XVO \cite{xvo} on seven of eight sets, and it trails the teacher by 0.05 to 0.60~m/s. With the GPS/IMU speed, the 2-s pose error is 0.107 to 0.190~m, within 0.04~m of the teacher's. Chained over 15-s segments with the GPS/IMU speed, the pose read-outs reach 0.80 to 1.13~m median ATE after SE(3) alignment; against scale-free odometry their advantage is metric scale rather than shape (Appendix~\ref{app:pose}).

\subsection{Planning on crash benchmarks}\label{sec:plan}
\begin{figure}[t]
\centering
\includegraphics[width=\columnwidth]{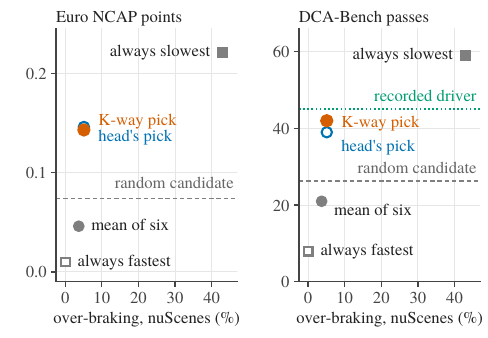}
\caption{\textbf{Picking a plan, rather than averaging the six, buys crash avoidance without braking everywhere.} Euro NCAP points (75-degree rig) and DCA-Bench passes against over-braking: the share of nuScenes windows where the plan falls more than 5~m behind the recorded driver at 3~s. Always taking the slowest candidate scores highest but over-brakes on 43\% of windows. Dashed: a uniformly random candidate; dotted: the recorded drivers, whose passes are near-contacts (Tables~\ref{tab:selsafe}, \ref{tab:brake}).}\label{fig:safety}
\end{figure}

Average displacement says little about whether a plan avoids a crash, so we also score one emitted plan per scenario on two crash benchmarks, open loop. \textbf{DCA-Bench} holds 100 real dashcam crashes, the positives of the Kaggle test split, reconstructed and cut at a point where a 6~m/s$^2$ brake can still avoid the crash. The model reads the real video up to the cut, and a plan passes if the ego box stays at least 0.3~m from every reconstructed road user over the next 4~s. \textbf{Euro NCAP} frontal scenarios \cite{euroncapcafc} give 356 crash and no-crash twin pairs, rendered in CARLA from the published scenario files for each model's camera rig. The score is the share of Euro NCAP points held, reported beside the false-brake rate on the no-crash twins.

The student passes 42 DCA-Bench scenes with the GPS/IMU speed (45 with its camera speed), against 54 for the teacher and at most 20.0 in expectation for the external planners, which receive the front video only. The recorded drivers pass 45, but those are near-contacts at reconstruction level rather than avoided crashes. On Euro NCAP the student holds 0.143 of the points without a single false brake, above Alpamayo R1 (0.116) and below Alpamayo 1.5 (0.171) and A2S (0.202) (Table~\ref{tab:plan}, Appendix~\ref{app:plan}).

\textbf{Picking a plan rather than averaging.} On DCA-Bench the K-way pick passes 42 scenes, the mean of the six candidate paths 21 (22 against 1 discordant clips, $p{=}5.7{\times}10^{-6}$), and a uniformly random candidate 26.3 in expectation. On Euro NCAP the pick passes 71 pairs against 15 for the mean on the single-camera rig. Averaging blends a braking candidate with faster ones and loses exactly the commitment that a crash scene needs. The K-way selector and the head's own ranking are indistinguishable here (42 against 39 passes); the value lies in choosing a candidate rather than averaging them.

Always taking the slowest candidate scores higher still (59 DCA passes, 0.221 NCAP points), but it does so by braking far more often (Fig.~\ref{fig:safety}). On ordinary nuScenes driving it falls more than 5~m behind the recorded driver at 3~s on 43\% of windows, against 5.1\% for the pick, and at the first commit instant it false-brakes on 14.0\% of the three-camera no-crash twins, against 1.1\% for the pick. The pick's planned deceleration stays within about 0.2~m/s$^2$ of the driver's on every set (Appendix~\ref{app:selsafe}).

\section{What we learned}\label{sec:why}
The controlled studies of this section use the same data, teacher targets, heads, optimiser and a 6\,000-step budget for every configuration, and score each one in the form in which it would run on the camera.

\subsection{The world-model prior}\label{sec:init}
\begin{figure}[t]
\centering
\includegraphics[width=\columnwidth]{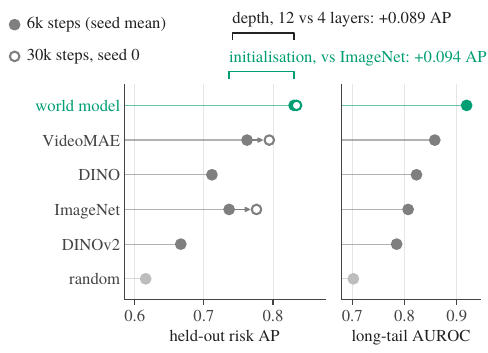}
\caption{\textbf{The in-domain world-model initialisation is worth about as much as depth.} Risk AP and long-tail AUROC of the 12-layer student from six initialisations, same recipe, 6\,000 steps (filled: seed mean). Open: 30\,000 steps, seed 0; the gaps narrow but remain (Table~\ref{tab:init30k}). Brackets: ImageNet weights to the world model, and 4 to 12 layers.}\label{fig:init}
\end{figure}

Changing only the trunk initialisation moves the student as much as changing its depth (Fig.~\ref{fig:init}, Table~\ref{tab:initbody}). From the in-domain world model the student reaches a held-out risk AP of 0.8305, from ImageNet weights 0.7365 and from random weights 0.6159. The ImageNet gap, 0.094 AP, is about the size of the gap between the 12- and 4-layer students (0.089 AP). Generic video pre-training helps: VideoMAE, the best public initialisation, closes about two fifths of the ImageNet gap. The world model stays ahead of it on every in-domain measure and on the held-out long-tail AUROC (0.919 against 0.858).

The advantage persists with more training. In a control at five times the budget (seed 0) the gaps narrow but remain clearly positive: from 0.092 to 0.058 risk AP against ImageNet and from 0.064 to 0.039 against VideoMAE (Table~\ref{tab:init30k}). The public initialisations also gain less where it matters for deployment: between the two budgets their camera-mode trajectory error gets worse (VideoMAE 2.179 to 2.502~m, ImageNet 2.552 to 2.857~m), while the world-model student's stays level (1.912 to 1.897~m).

Neither the transformer nor a self-supervised objective explains the gap by itself. With the same ImageNet weights the ViT and the streaming CNN reach the same composite, and DINO is level with supervised ImageNet (Appendix~\ref{app:init}). What transfers, in these controls, is in-domain, temporal pre-training: for a small model on a finite budget, knowledge of how driving scenes evolve came mostly with the initialisation.

\subsection{Architecture under a fixed budget}\label{sec:arch}

\begin{figure*}[t]
\centering
\includegraphics[width=\textwidth]{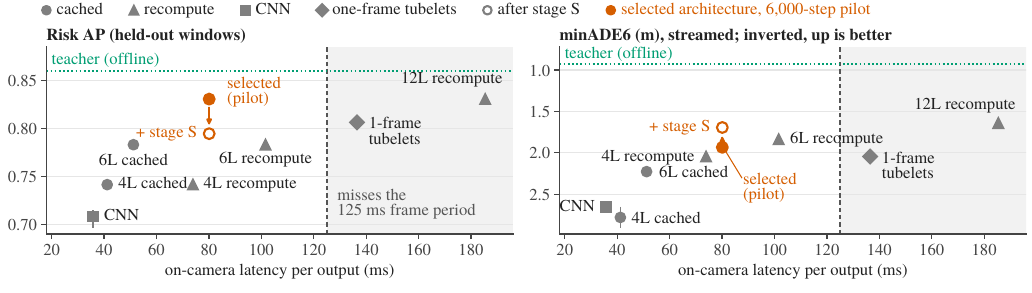}
\caption{\textbf{Caching makes depth affordable.} Within the 125~ms frame period the 12-layer cached student has the highest risk AP and, after streaming training (stage S), the lowest streamed trajectory error. Every point is a 6\,000-step pilot (Table~\ref{tab:arch}, mean and seed range; up is better in both panels); the highlighted point is the selected architecture at pilot scale, not the deployed checkpoint. The 12-layer recompute is the pilot BASE weights run as a window recompute: its measured 185.4~ms with their window-mode values (Table~\ref{tab:winmode}).}\label{fig:tradeoff}
\end{figure*}

Given a 125~ms budget, compute can go into depth, temporal resolution, repeated recomputation or a cheaper backbone family. Table~\ref{tab:arch} and Fig.~\ref{fig:tradeoff} compare these options: the 12-layer student cached with two streams (BASE); 6- and 4-layer students, both cached and recomputing every frame; one-frame tubelets with one cached stream; and a streaming CNN (MobileNetV3-Large with causal temporal convolutions, a GRU and the same heads). Risk AP is measured on 3\,181 held-out windows (teacher 0.860), and minADE6 on chunk99 in camera mode, streamed through the real preceding video.

Caching changes the price of depth. On the camera NPU a cached layer costs about 5~ms per tick, against 13.9~ms for a layer of the window recompute. At that price the 12-layer cached student fits the frame period and has the highest risk AP of the configurations we compared that fit. The cached 6-layer student is 30~ms faster but worse on every column, and the 4-layer student falls further behind. The streaming CNN is the fastest option and the weakest on risk, pose and speed. One-frame tubelets come closest on quality, but their 1\,024 tokens take 136.5~ms per output and miss the budget.

The one place where a shallow model holds an advantage is instructive. The 6-layer window recompute (101.6~ms) has a lower camera-mode trajectory error than window-trained BASE (1.838 against 1.934~m), because a recompute sees the same kind of input it was trained on. The fix is to train the cache rather than abandon it: with 2\,000 steps of streaming training, BASE overtakes the 6-layer recompute on all four columns while remaining faster.

\subsection{What distillation transfers}\label{sec:kd}
At pilot scale the teacher's value sits in its outputs. Training on labels alone costs 0.055 risk AP and 0.038 composite, while distilling only the output-level targets matches the full loss on every column, and removing any single representation term leaves risk AP within seed noise (Table~\ref{tab:lossabl}, Appendix~\ref{app:recipe}). Hard labels still matter: training on the teacher's risk probability alone ($\lambda{=}1.0$) costs 0.019 AP. The final recipe applies the representation terms in a dedicated 120\,000-step phase, whose contribution we did not ablate. The simplest reading of the pilots is that the world-model initialisation already supplies the representation, and distillation teaches the student what to do with it.

\subsection{Training the stream}\label{sec:streamlearn}
\begin{figure}[t]
\centering
\includegraphics[width=\columnwidth]{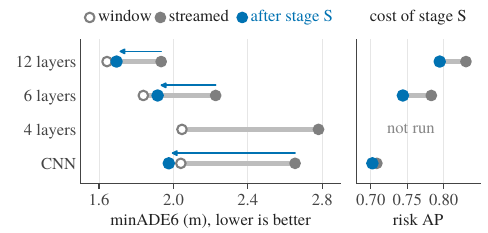}
\caption{\textbf{Training through the cache recovers most of the streaming penalty.} Left: chunk99 minADE6 of window-trained pilots as a cold window (open), streamed through real history (grey) and after 2\,000 steps of streaming training, stage S (blue). Right: the risk AP cost of stage S (Tables~\ref{tab:arch}, \ref{tab:stageS}).}\label{fig:stream}
\end{figure}

Models trained on windows lose trajectory accuracy when they stream through real history. BASE's chunk99 minADE6 rises by 17.7\% from window to camera mode, and shallower students lose more (17 to 24\% at 6 layers, 29 to 43\% at 4). Two thousand steps of streaming training recover most of the loss for BASE (1.694~m in camera mode against 1.643~m as a cold window) at a cost of 0.035 risk AP (Fig.~\ref{fig:stream}, Table~\ref{tab:stageS}). The final recipe makes the same trade in its deployed-regime stages, and on the official sets the cost appears in the alert rather than in ranking: the stages raise Kaggle AP by 0.010 and leave long-tail AP unchanged, while the alerted fraction falls by 0.016 and mTTA by 0.05~s (Table~\ref{tab:stages}).

The second stream buys detection and lead time rather than ranking. Either phase alone keeps Kaggle AP within 0.009 and long-tail AP within 0.003 of the pair, but alerts on 0.73 or 0.69 of the long-tail positives instead of 0.77, and 0.06 to 0.08~s later (Table~\ref{tab:streamab}, Appendix~\ref{app:risk}). The two phases are exchangeable but not identical, and adjacent outputs from different streams jitter more than consecutive outputs of one stream; the shipped smoother absorbs this.

\section{On the camera}\label{sec:deploy}
\begin{figure*}[t]
\centering
\includegraphics[width=\textwidth]{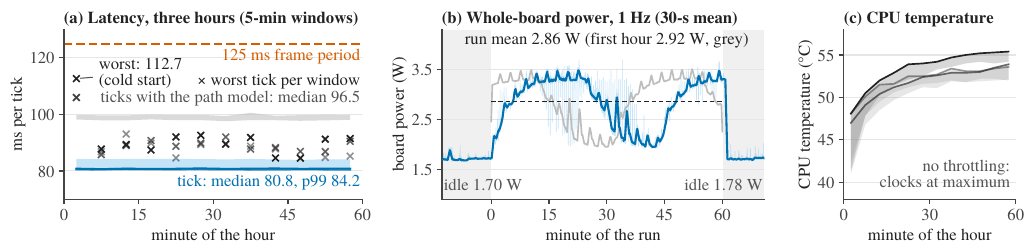}
\caption{\textbf{An hour on the camera: latency stays far inside the frame period at about 2.9~W.} Three documented hours, 28\,800 ticks each. (a) Per 5-minute window: median tick (lines) to p99 (band), worst tick (crosses; 112.65~ms at the cold start) and ticks that also run \pathmodel (grey; median 96.54~ms). (b) Third hour's board power, 1~Hz and 30-s mean, with idle baselines; grey: first hour (2.92~W mean). (c) CPU temperature; clocks stayed at maximum.}\label{fig:device}
\end{figure*}

\begin{table}[t]
\centering\scriptsize
\caption{On-camera cost per output (RV1126B NPU, fp16, median ms per pass including copies), outputs per second ($1000/\mathrm{ms}$ capped at 8~fps; the 12-layer recompute also measured free-running) and NPU memory per stream context (weights + internal buffers, MB). The loop opens two contexts: 190~MB of available memory at open, 338~MB peak resident, 442~MB available at minimum over the hour.}\label{tab:npu}
\setlength{\tabcolsep}{2pt}
\resizebox{\columnwidth}{!}{\begin{tabular}{lcccc}
\toprule configuration & ms & outputs/s & fits & NPU MB\\\midrule
\textbf{\edge}: 12L cached, two streams & 80.1 & 8 & yes & 57.0 + 12.9\\
12L window recompute & 185.4 & 5.39 (5.35 measured) & no & 57.1 + 10.7\\
8L window recompute & 129.8 & 7.7 & no & 42.8 + 10.7\\
6L window recompute & 101.6 & 8 & yes & 35.6 + 10.7\\
6L cached, two streams & 51.2 & 8 & yes & 35.6 + 8.7\\
4L window recompute & 73.9 & 8 & yes & 28.5 + 10.7\\
4L cached, two streams & 41.2 & 8 & yes & 28.4 + 7.6\\
one-frame tubelets, cached & 136.5 & 7.3 & no & 56.8 + 26.5\\
streaming CNN & 35.8 & 8 & yes & 22.5 + 5.9\\
Flash-Lite 2.0 (risk only, 256 px) & 1\,601.3 & 0.62 & no & 45.3 + 143.5\\
\teacher (1.04B) & \multicolumn{4}{l}{does not run on the camera}\\\bottomrule
\end{tabular}}
\end{table}

\textbf{Where the time goes.} Table~\ref{tab:npu} lists the on-camera cost of each configuration. A tick is one stream step: the NPU graph, the CPU selector and the copies of the cache ring and risk memory. In the session that also timed the window pass, 68.6~ms of the 80.1~ms tick is the NPU graph, 10.2~ms the selector and 1.3~ms the copies. On the NPU alone a cached step is 2.7$\times$ faster than a full-window pass (68.6 against 184.2~ms), and 2.3$\times$ end to end. The result is one output per frame, each available 81~ms after its frame. A free-running 12-layer recompute that always takes the newest frame manages 5.35 outputs per second, each a median 249.5~ms stale. The deployed model has 29.13M parameters (28.25M trunk and heads, 0.59M risk memory, 0.29M selector); with \pathmodel on the CPU the deployed stack holds 37.8M.

\textbf{An hour on the device.} We ran the full deployed loop (two streams, selector, cache ring, risk memory, \pathmodel and alert logic) for 60 minutes on the camera, 28\,800 ticks at default clocks. No tick exceeded 125~ms. The median tick was 80.79~ms, the 99th percentile 84.19~ms and the worst 112.65~ms, at a cold start; ticks that also ran \pathmodel had a median of 96.54~ms. The clocks never throttled, and two repeats of the hour gave 80.58 and 80.59~ms. The device's risk logits matched the floating-point reference to a mean absolute difference of 0.0144, and the alert decision was identical on all 27\,526 outputs. Fig.~\ref{fig:device} shows the three hours. The loop was fed pre-made patch tensors released on a 125~ms clock, so capture, decode and resize were timed separately (Appendix~\ref{app:deploy}).

\textbf{Memory, power and input latency.} The process peaks at 338~MB resident on the 1~GB board. The whole board draws 2.92~W on average over the hour, 0.365~J per output, of which 0.155~J is above its idle draw. Converting a captured frame to the model's input on the board's CPU takes 5.7~ms from a 360p stream and 38.9~ms from 1080p; frames are converted on arrival, in parallel with the NPU, so frame to alert is at least about 86.5~ms from the ISP's 360p channel, plus the ISP's own capture time.

\textbf{Jetson and int8.} On three Jetson modules the student's full window pass is 9.0 to 27.2$\times$ faster than the teacher's (Table~\ref{tab:jet}, Appendix~\ref{app:deploy}). Post-training int8 does not rescue window recomputation: the 12-layer window still takes 153.1~ms. The cached tick is the graph that quantises best, dropping to 54.5~ms (Table~\ref{tab:int8}).

\section{Discussion and limitations}\label{sec:limits}
\textbf{Capacity and prior knowledge.} The studies point to a division of labour. The in-domain world model supplies the representation of driving scenes; in our pilots a small student did not make up for it with more training steps or a public initialisation. Distillation contributes mainly through the teacher's outputs. The architecture's job is to spend the frame budget on depth, which the cache makes affordable, and training in the deployed regime pays off because a stream sees a different history than a window. At the pilot budget the prior is worth about as much as eight layers of depth, and unlike depth it costs nothing at inference. The student inherits the world model through its initialisation and the teacher's targets, and predicts the task outputs directly rather than future latent frames.

\textbf{Limitations.} The architecture, initialisation and loss-term studies are 6\,000-step pilots, about 2\% of the 259\,000-step recipe, with one to three seeds. The 30\,000-step initialisation control has a single seed, the depth comparison was not repeated at that budget, and the deployed model has no seed-variance estimate. The world model was pre-trained with the student's own tubelet embedding and rotary positions, to which the public checkpoints had to be adapted, which favours it in these controls. The representation phase of the final recipe was not ablated, and the pilot data carry no teacher mask.

On the benchmarks, DAD has only 13 positives and DoTA and DADA-2000 are saturated. The Kaggle clips carry no speed channel, so the published DCA-Bench rows of the BADAS models use the camera speed. The planning benchmarks are open loop: recorded traffic does not react, the recorded drivers' DCA-Bench passes are near-contacts, and Euro NCAP is rendered. The Alpamayo comparison is not input-matched (Table~\ref{tab:fair}), and their out-of-rig cells depend on mapping other cameras into their slots.

On the device, the sustained run used pre-made tensors, so the frame-to-alert figure is a lower bound that excludes the ISP. The measurements come from one camera unit without an ambient sensor, the board's power draw follows a 40-minute cycle that its kernel does not expose, and quantisation-aware training and per-configuration Jetson timing were not run.

\section{Conclusion}
A 1.04B driving world model can be distilled into a 29M student that keeps all four outputs and runs on a dashcam NPU at frame rate. A key-value cache and two phase-shifted streams give one output per 125~ms frame, which a window recompute (185.4~ms) does not. The student ranks collision risk close to far larger models, picks cautious plans on rendered and reconstructed crashes, and estimates ego-motion from one camera and a speed value. Its cost is later alerts.

\FloatBarrier
\clearpage
{\footnotesize\setlength{\itemsep}{0pt}\setlength{\parskip}{0pt}\bibliographystyle{ieeenat_fullname}\bibliography{main}}

\clearpage
\appendix
\section{Appendix: detail tables and analyses}
\subsection{Evaluation protocol details}\label{app:protocol}
\textbf{Separation.} Exclusion from the training corpus is by id, through one forbid list that unions every evaluation id list we hold (10\,126 ids, chunk99 and gold-eval-644 included, applied at enumeration, build and merge), and by a 256-bit perceptual hash of every training tick-end frame against every evaluation video. The corpus holds one stream per source video, the unit of split. The world model's pre-training corpus excludes all evaluation footage.

\textbf{Risk.} Kaggle is scored in the competition's single-window protocol (the window ending at the clip's last frame) and in a sliding protocol (every window at stride one frame, clip score the maximum). The long-tail set carries the event time inside each clip. DAD, DoTA and DADA-2000 follow the benchmark's ego-centric re-annotation and its synthetic-negative rule (Appendix~\ref{app:risk}). mTTA is the event time minus the start of the first sustained alert at the protocol's 0.75 threshold, averaged over the positives with such an alert. The published rows of the other models are scored on each package's output; the \edge rows are raw window probabilities. The cached-stream series come from the PyTorch cached streamer on a GPU; the device's fp16 graph matches that reference to a mean absolute risk-logit difference of 0.015 (maximum 0.039). Intervals are 95\% clip-level bootstraps (2\,000 resamples, stratified by class, the same resamples for every model on a set, so differences are paired).

\textbf{Trajectory, speed and pose.} Window counts: nuScenes val (272), Argoverse~2 Sensor (150) and TbV (532), Waymo Open (404), all with survey-grade localisation; PhysicalAI gold-eval-644 (644 windows) and chunk99 (1\,200) with the provider's ego tracks; two \nxl sets (1\,076 and 741); KITTI (112) and NVIDIA-native (200). The 64 ground-truth waypoints are at 10~Hz in the ego frame. The academic sets are lens-matched to the dashcam contract before the square resize. Intervals are 95\% cluster bootstraps over clips or scenes. chunk99 was the development set of the recipe and of the pilots of Sec.~\ref{sec:why} and is not used for headline claims.
\subsection{Recipe stages}\label{app:recipe}
Table~\ref{tab:recipe} gives the recipe stages on the development set (chunk99, 1\,200 windows). The score is the composite defined in Appendix~\ref{app:init} (mean of four teacher-relative terms: minADE6, pose ATE, speed error and risk AP; 1 = teacher level), here at window level along the full recipe, so it is not comparable with the 6\,000-step pilot composites of Table~\ref{tab:init}. The representation-first row adds 160\,000 steps as well as the representation terms, so its gain is a stage-sequence result, not a loss-term result. Table~\ref{tab:lossabl} ablates the loss terms at pilot scale (6\,000 steps, seeds 0 and 1 against BASE's three, window mode): labels alone lose 0.038 composite, 0.055 risk AP, 0.044 val800 AUPRC and 0.055~m minADE6 on both seeds; output-only distillation sits at BASE on every column (composite $+0.004$, risk AP $-0.004$, minADE6 $+0.001$~m); removing the $1-\mathrm{CKA}$ terms, the attention-map KL or the readout and token projection leaves risk AP and val800 AUPRC inside the seed range and moves the composite by $+0.008$, $+0.006$ and $-0.000$, with pose ATE 0.008 to 0.009~m better without the CKA or attention term; $\lambda{=}1.0$ (no hard label) costs 0.019 risk AP and $\lambda{=}0.5$ is not separable from 0.7. The pilot adds the representation terms jointly from step 0, so a benefit that needs the long representation phase cannot show there, and the pilot data carry no teacher mask, so masking was not ablated. The labels-only seed-0 run is the pilot arm of BASE seed 0 (0.5625 against 0.6015 composite). The GPU count of the two earliest runs, the pilot four-head run and the representation-first phase, was not recorded.

\textbf{Stages in detail.} The window-trained chain starts from the world-model initialisation with a representation-only phase of 120\,000 steps (trunk $10^{-4}$, heads $3{\times}10^{-4}$, warm-up 1\,000, trunk frozen for the first 300 steps), then a joint phase of 50\,000 steps of which step 40\,000 is kept (the same rates, warm-up 500, batch 256 on 8 GPUs), then five stages at trunk $3{\times}10^{-5}$ and heads $2{\times}10^{-4}$ unless stated: soft teacher risk targets (17\,500 steps kept of 20\,000), a 30\,000-step stage at trunk $10^{-4}$, teacher speed and pose targets beside the labels (20\,000), the camera's activation, GELU replaced by the sigmoid form the NPU runs (10\,000), and a sequence pass through the key-value cache with the 8-tick risk memory (12\,500 kept of 15\,000). Every stage uses AdamW with linear warm-up and cosine decay to 1\%, and checkpoints are picked on the development composite. The trajectory, pose and speed heads are then refit on the frozen trunk (8\,000, 8\,000 and 6\,000 steps at $10^{-4}$, $10^{-4}$ and $5{\times}10^{-5}$, batch 1\,024) on a 50/50 mix of cold-window and streamed features, followed by the selector (30 epochs, epoch 1 kept) and the stitcher (8 epochs, epoch 7 kept). Finally three deployed-regime stages of 3\,000 steps each (learning rate $2{\times}10^{-6}$, warm-up 100, cosine to 1\%, 2 GPUs with 16 streams of 8 ticks) train the whole model with the cache carried across ticks in the two-stream layout and the risk memory in place, on labelled \nxl video, with all four heads also distilled from the fixed head-refit model; the read-out at every gate is the mean of the step-2\,500 and step-3\,000 checkpoints, a rule registered before the runs, and the final weights are that mean of the last stage. About 259\,000 kept trunk steps lie on this path from the representation-first phase onward (278\,000 run, counting a 4\,000-step risk-only probe that precedes it), so the 6\,000-step pilots of Sec.~\ref{sec:why} are about 2\% of it and the 30\,000-step control about 12\%. Read out on the cached stream, the three deployed-regime stages raise Kaggle AP by 0.010 [0.005, 0.015] and AUROC by 0.005 over the head-refit model, leave long-tail AP and AUROC unchanged, and cost 0.016 of the long-tail alerted fraction ($-0.016$ [$-0.030$, $-0.005$]) and 0.05~s of mTTA (0.93 to 0.88~s; $-0.05$ [$-0.10$, $+0.00$], interval includes zero). The first stage carries both the gain and the warning cost, the second recovers part of the warning at no AP cost, the third is flat (Table~\ref{tab:stages}). The pilot models of Sec.~\ref{sec:why} have 28.25M parameters, without the risk memory and the selector. The frozen corpus snapshot holds 221\,572 streams and 5\,842\,530 training ticks; its 196 reconstruction videos are the 378 candidates less 182 reconstructions of Kaggle-train videos dropped as hash duplicates of streams already in the corpus.

\begin{table*}[h!]
\centering\scriptsize
\caption{Recipe stages (window level, chunk99 development set). Composite: mean of four teacher-relative terms (Appendix~\ref{app:init}). Rows are cumulative from the second row; the first row is a sibling pilot of the same generation, not an ancestor. Steps: the kept checkpoint's step, with the run length in parentheses where it differs; lr: trunk / heads (AdamW, linear warm-up, cosine decay); checkpoints of the window chain were picked on this composite (best within 0.005, then highest risk AP). Risk AP is the stage-chain risk evaluation of the development run; it is not the 3\,181-window held-out set of Table~\ref{tab:arch} (teacher 0.860 there), so the two are not comparable. The final weights are the mean of the last deployed-regime stage's step-2\,500 and step-3\,000 checkpoints, the read-out registered for every gate; the deployed-regime stages were selected on validation streams, not on this composite.}\label{tab:recipe}
\setlength{\tabcolsep}{3pt}
\begin{tabular}{lrlcc}
\toprule stage & steps & lr trunk / heads & composite & risk AP\\\midrule
four-head distillation (pilot generation) & 50k + 50k heads-only & $10^{-4}$ / $3{\times}10^{-4}$, then heads $10^{-4}$ & 0.738 & 0.885\\
+ representation-first & 120k + 40k (of 50k) & $10^{-4}$ / $3{\times}10^{-4}$ & 0.822 & --\\
+ soft teacher risk targets & 17.5k (of 20k) & $3{\times}10^{-5}$ / $2{\times}10^{-4}$ & 0.831 & 0.908\\
+ trunk lr $10^{-4}$ & 30k & $10^{-4}$ / $2{\times}10^{-4}$ & 0.830 & 0.908\\
+ teacher speed/pose beside labels & 20k & $3{\times}10^{-5}$ / $2{\times}10^{-4}$ & 0.835 & 0.910\\
+ camera activation (sigmoid GELU; window-trained final) & 10k & $3{\times}10^{-5}$ / $2{\times}10^{-4}$ & 0.832 & 0.909\\
+ sequence training through the cache, risk memory & 12.5k (of 15k) & $3{\times}10^{-5}$ / $2{\times}10^{-4}$ & 0.830 & 0.907\\\midrule
heads refit on the frozen trunk (cold + streamed features) & 8k / 8k / 6k & heads $10^{-4}$, $10^{-4}$, $5{\times}10^{-5}$ & -- & --\\
deployed-regime stages, cache carried, risk memory & $3\times3$k & $2{\times}10^{-6}$ & -- & --\\\bottomrule
\end{tabular}
\end{table*}

\begin{table*}[h!]
\centering\scriptsize
\caption{Distillation loss terms at pilot scale: 6\,000 steps, window mode, same data, heads and schedule as BASE; mean over seeds with the per-seed values in small type. val800: AUPRC and recall at 10\% false-positive rate on 1\,580 validation streams. Lower block: paired difference to BASE on seeds 0 and 1 (variant minus BASE). The final recipe applies the representation terms in a separate 120\,000-step phase, which this pilot does not reproduce.}\label{tab:lossabl}
\setlength{\tabcolsep}{4pt}
\resizebox{\textwidth}{!}{\begin{tabular}{lcccccccc}
\toprule variant & seeds & composite & risk AP & val800 AUPRC & val800 recall & minADE6 (m) & pose ATE (m) & speed err\\\midrule
BASE (all terms, $\lambda{=}0.7$) & 3 & 0.601 \,{\scriptsize 0.601, 0.599, 0.603} & 0.830 \,{\scriptsize 0.826, 0.833, 0.832} & 0.931 \,{\scriptsize 0.931, 0.933, 0.929} & 0.807 \,{\scriptsize 0.817, 0.806, 0.799} & 1.643 \,{\scriptsize 1.624, 1.666, 1.638} & 0.268 \,{\scriptsize 0.270, 0.270, 0.264} & 0.132 \,{\scriptsize 0.131, 0.132, 0.134} \\
no $1-\mathrm{CKA}$ (output, blocks 2/5/8) & 2 & 0.608 \,{\scriptsize 0.608, 0.608} & 0.827 \,{\scriptsize 0.825, 0.830} & 0.934 \,{\scriptsize 0.936, 0.932} & 0.812 \,{\scriptsize 0.817, 0.806} & 1.619 \,{\scriptsize 1.616, 1.621} & 0.261 \,{\scriptsize 0.258, 0.264} & 0.129 \,{\scriptsize 0.131, 0.128} \\
no attention-map KL & 2 & 0.607 \,{\scriptsize 0.609, 0.604} & 0.825 \,{\scriptsize 0.827, 0.824} & 0.928 \,{\scriptsize 0.928, 0.929} & 0.795 \,{\scriptsize 0.791, 0.799} & 1.632 \,{\scriptsize 1.611, 1.653} & 0.262 \,{\scriptsize 0.261, 0.263} & 0.128 \,{\scriptsize 0.128, 0.128} \\
no readout / token projection & 2 & 0.600 \,{\scriptsize 0.600, 0.601} & 0.825 \,{\scriptsize 0.823, 0.827} & 0.933 \,{\scriptsize 0.931, 0.936} & 0.807 \,{\scriptsize 0.801, 0.813} & 1.663 \,{\scriptsize 1.670, 1.656} & 0.267 \,{\scriptsize 0.265, 0.270} & 0.129 \,{\scriptsize 0.130, 0.128} \\
output-level only (no representation term) & 2 & 0.605 \,{\scriptsize 0.602, 0.608} & 0.826 \,{\scriptsize 0.824, 0.828} & 0.933 \,{\scriptsize 0.932, 0.934} & 0.813 \,{\scriptsize 0.823, 0.804} & 1.646 \,{\scriptsize 1.650, 1.642} & 0.262 \,{\scriptsize 0.262, 0.262} & 0.129 \,{\scriptsize 0.133, 0.126} \\
labels only (no teacher) & 2 & 0.562 \,{\scriptsize 0.562, 0.562} & 0.775 \,{\scriptsize 0.769, 0.781} & 0.887 \,{\scriptsize 0.884, 0.891} & 0.672 \,{\scriptsize 0.662, 0.683} & 1.700 \,{\scriptsize 1.693, 1.707} & 0.293 \,{\scriptsize 0.291, 0.296} & 0.144 \,{\scriptsize 0.143, 0.145} \\
$\lambda{=}0.5$ & 2 & 0.605 \,{\scriptsize 0.602, 0.608} & 0.838 \,{\scriptsize 0.843, 0.834} & 0.928 \,{\scriptsize 0.929, 0.928} & 0.808 \,{\scriptsize 0.810, 0.806} & 1.663 \,{\scriptsize 1.677, 1.650} & 0.261 \,{\scriptsize 0.263, 0.258} & 0.133 \,{\scriptsize 0.135, 0.131} \\
$\lambda{=}1.0$ (teacher target only) & 2 & 0.601 \,{\scriptsize 0.606, 0.596} & 0.811 \,{\scriptsize 0.810, 0.811} & 0.930 \,{\scriptsize 0.930, 0.930} & 0.811 \,{\scriptsize 0.806, 0.815} & 1.628 \,{\scriptsize 1.591, 1.665} & 0.264 \,{\scriptsize 0.257, 0.270} & 0.130 \,{\scriptsize 0.132, 0.128} \\\midrule
no $1-\mathrm{CKA}$ (output, blocks 2/5/8) & 0,1 & +0.008 \,{\scriptsize [+0.007, +0.009]} & -0.002 \,{\scriptsize [-0.001, -0.003]} & +0.002 \,{\scriptsize [+0.005, -0.000]} & +0.000 \,{\scriptsize [+0.000, +0.000]} & -0.027 \,{\scriptsize [-0.008, -0.046]} & -0.009 \,{\scriptsize [-0.012, -0.006]} & -0.002 \,{\scriptsize [-0.001, -0.004]} \\
no attention-map KL & 0,1 & +0.006 \,{\scriptsize [+0.008, +0.005]} & -0.005 \,{\scriptsize [+0.000, -0.010]} & -0.003 \,{\scriptsize [-0.003, -0.004]} & -0.017 \,{\scriptsize [-0.026, -0.008]} & -0.013 \,{\scriptsize [-0.013, -0.013]} & -0.008 \,{\scriptsize [-0.009, -0.007]} & -0.004 \,{\scriptsize [-0.003, -0.004]} \\
no readout / token projection & 0,1 & -0.000 \,{\scriptsize [-0.002, +0.001]} & -0.005 \,{\scriptsize [-0.003, -0.007]} & +0.001 \,{\scriptsize [-0.000, +0.003]} & -0.004 \,{\scriptsize [-0.015, +0.006]} & +0.018 \,{\scriptsize [+0.046, -0.010]} & -0.003 \,{\scriptsize [-0.005, -0.000]} & -0.002 \,{\scriptsize [-0.001, -0.003]} \\
output-level only (no representation term) & 0,1 & +0.004 \,{\scriptsize [+0.000, +0.009]} & -0.004 \,{\scriptsize [-0.002, -0.005]} & +0.001 \,{\scriptsize [+0.001, +0.001]} & +0.002 \,{\scriptsize [+0.006, -0.003]} & +0.000 \,{\scriptsize [+0.026, -0.025]} & -0.008 \,{\scriptsize [-0.008, -0.008]} & -0.002 \,{\scriptsize [+0.001, -0.006]} \\
labels only (no teacher) & 0,1 & -0.038 \,{\scriptsize [-0.039, -0.038]} & -0.055 \,{\scriptsize [-0.058, -0.052]} & -0.044 \,{\scriptsize [-0.047, -0.042]} & -0.139 \,{\scriptsize [-0.155, -0.123]} & +0.055 \,{\scriptsize [+0.070, +0.040]} & +0.023 \,{\scriptsize [+0.021, +0.025]} & +0.013 \,{\scriptsize [+0.012, +0.013]} \\
$\lambda{=}0.5$ & 0,1 & +0.005 \,{\scriptsize [+0.001, +0.008]} & +0.008 \,{\scriptsize [+0.016, +0.001]} & -0.003 \,{\scriptsize [-0.001, -0.005]} & -0.003 \,{\scriptsize [-0.006, +0.000]} & +0.018 \,{\scriptsize [+0.053, -0.017]} & -0.009 \,{\scriptsize [-0.007, -0.012]} & +0.001 \,{\scriptsize [+0.004, -0.001]} \\
$\lambda{=}1.0$ (teacher target only) & 0,1 & +0.000 \,{\scriptsize [+0.004, -0.004]} & -0.019 \,{\scriptsize [-0.016, -0.022]} & -0.002 \,{\scriptsize [-0.001, -0.003]} & -0.001 \,{\scriptsize [-0.010, +0.009]} & -0.017 \,{\scriptsize [-0.033, -0.002]} & -0.006 \,{\scriptsize [-0.013, +0.000]} & -0.002 \,{\scriptsize [+0.001, -0.004]} \\
\bottomrule
\end{tabular}}
\end{table*}

\subsection{Architecture and initialisation: composite, seeds, learning rate, out of domain, stage S}\label{app:init}
\begin{table}[h!]
\centering\scriptsize
\caption{\textbf{Trunk initialisation}, same architecture (BASE), recipe and 6\,000 steps; window mode, mean over seeds. Risk AP on the held-out windows, minADE6 (m) on chunk99, AUROC on the long-tail (LT) test set. Seeds, composites and the learning-rate sweep: Table~\ref{tab:init}.}\label{tab:initbody}
\setlength{\tabcolsep}{3pt}
\begin{tabularx}{\columnwidth}{@{}Xlccc@{}}
\toprule
initialisation & data & risk AP & minADE6 & LT AUROC\\\midrule
\srow world model (ours) & driving video & \textbf{0.8305} & \textbf{1.643} & \textbf{0.919}\\
VideoMAE \cite{videomae} & video & 0.7624 & 1.900 & 0.858\\
DINO \cite{dino} & images & 0.7117 & 2.040 & 0.823\\
ImageNet \cite{imagenet} & images, labels & 0.7365 & 2.101 & 0.807\\
DINOv2 \cite{dinov2} & images & 0.6666 & 2.266 & 0.785\\
random & none & 0.6159 & 2.323 & 0.702\\
\bottomrule
\end{tabularx}
\end{table}
\begin{table}[h!]
\centering\scriptsize
\caption{\textbf{Architectures under the frame budget}, at a matched 6\,000-step budget (stage S: 8\,000), each in the form in which it runs on the camera; mean over seeds. L: layers; cached rows run two streams; S: streaming training (Sec.~\ref{sec:streamlearn}); CNN: MobileNetV3-Large with causal temporal convolutions and a GRU. Risk AP on 3\,181 held-out windows; minADE6 on chunk99, streamed through the preceding video; ms: median per output on the camera NPU. Seeds, GMACs, pose and speed: Table~\ref{tab:archfull}; seed ranges: Table~\ref{tab:seedrange}.}\label{tab:arch}
\setlength{\tabcolsep}{4pt}
\begin{tabularx}{\columnwidth}{@{}Xcccc@{}}
\toprule
configuration & risk AP & minADE6 (m) & ms & fits\\\midrule
\srow 12L cached (BASE) & \textbf{0.8305} & 1.934 & 80.1 & yes\\
\srow 12L cached + S & 0.7945 & \textbf{1.694} & 80.1 & yes\\
6L cached & 0.7830 & 2.227 & 51.2 & yes\\
6L cached + S & 0.7440 & 1.915 & 51.2 & yes\\
6L recompute & 0.7830 & 1.838 & 101.6 & yes\\
4L cached & 0.7414 & 2.780 & 41.2 & yes\\
4L recompute & 0.7414 & 2.046 & 73.9 & yes\\
CNN, streaming & 0.7083 & 2.654 & \textbf{35.8} & yes\\
CNN, streaming + S & 0.7022 & 1.975 & \textbf{35.8} & yes\\
1-frame tubelets & 0.8063 & 2.045 & 136.5 & no\\
\bottomrule
\end{tabularx}
\end{table}
\begin{table*}[h!]
\centering\scriptsize
\caption{Architectures, full version of Table~\ref{tab:arch}: matched 6\,000-step budget (stage-S rows: 8\,000), each in the form in which it runs on the camera; mean over seeds (``3 (2)'': three seeds trained, camera-mode minADE6 on two). ms: median per output on the camera NPU (cached rows: the deployed two-stream tick; recompute rows: the window pass; timing sessions in Appendix~\ref{app:deploy}). Risk AP, pose ATE and speed error are scored on cold clips, where window and camera mode coincide, so cached and recompute rows of one depth share them; minADE6 (6.4~s, GPS/IMU speed) is in camera mode. Seed ranges: Table~\ref{tab:seedrange}; stage S: Table~\ref{tab:stageS}.}\label{tab:archfull}
\setlength{\tabcolsep}{5pt}
\resizebox{\textwidth}{!}{\begin{tabular}{lccccccccc}
\toprule configuration & params (M) & GMACs (window) & ms & fits 125~ms & seeds & risk AP & minADE6 (m) & pose ATE (m) & speed err\\\midrule
BASE, 12 layers, cached, two streams & 28.25 & 14.04 & 80.1 & yes & 3 & \textbf{0.8305} & 1.934 & \textbf{0.2680} & \textbf{0.1322}\\
BASE + stage S (streaming training) & 28.25 & 14.04 & 80.1 & yes & 2 & 0.7945 & \textbf{1.694} & 0.2685 & 0.1373\\
6 layers, cached, two streams & 17.61 & 7.40 & 51.2 & yes & 3 & 0.7830 & 2.227 & 0.2991 & 0.1587\\
6 layers, cached + stage S & 17.61 & 7.40 & 51.2 & yes & 2 & 0.7440 & 1.915 & 0.3091 & 0.1664\\
6 layers, window recompute & 17.61 & 7.40 & 101.6 & yes & 3 & 0.7830 & 1.838 & 0.2991 & 0.1587\\
4 layers, cached, two streams & 14.06 & 5.18 & 41.2 & yes & 2 & 0.7414 & 2.780 & 0.3267 & 0.1928\\
4 layers, window recompute & 14.06 & 5.18 & 73.9 & yes & 2 & 0.7414 & 2.046 & 0.3267 & 0.1928\\
streaming CNN & 11.55 & 3.54 & 35.8 & yes & 3 (2) & 0.7083 & 2.654 & 0.3666 & 0.1982\\
streaming CNN + stage S & 11.55 & 3.54 & 35.8 & yes & 2 & 0.7022 & 1.975 & 0.3825 & 0.2025\\
one-frame tubelets, cached & 27.96 & 32.50 & 136.5 & no & 3 (2) & 0.8063 & 2.045 & 0.2881 & 0.1432\\
\bottomrule
\end{tabular}}
\end{table*}

\textbf{Composite.} The pilot tables summarise the four tasks with a composite, the mean of four teacher-relative terms (higher is better): teacher over student for chunk99 trajectory minADE6 (teacher 0.9331~m), for pose ATE (0.1384~m) and for relative speed error (0.0470), and student over teacher for risk AP on 3\,181 held-out risk windows (teacher 0.860). Camera mode scores the cached stream through real preceding video; window mode scores the cold 16-frame window. Seeds: BASE, the 6-layer student, the CNN and one-frame tubelets have three seeds (the camera-mode columns of the CNN and one-frame rows come from two of them, written 3 (2)), the 4-layer student and the stage-S rows two; VideoMAE, DINO and DINOv2 are single-seed, ImageNet and random two seeds. In camera mode BASE and BASE with stage S have the highest composites (0.5800 and 0.5832, overlapping seed ranges 0.579-0.582 and 0.581-0.585); the cached 6-layer student reaches 0.5222 (0.5443 as window recompute), the cached 4-layer student 0.4665 (0.4964 as recompute, 0.084 below BASE), the streaming CNN 0.4455 (0.4708 with stage S) and one-frame tubelets 0.5495.

\textbf{Adapting public checkpoints.} The 2-frame patch embedding of VideoMAE maps one to one onto the student's tubelet embedding. The image checkpoints (ImageNet ViT-S/16, DINO ViT-S/16, DINOv2 ViT-S/14) are inflated: the 2-D patch embedding is repeated over the two frames and divided by two, so a static clip reproduces the 2-D embedding; DINOv2's 14-px embedding is first resampled to 16~px and its LayerScale gains folded into the projections. Every initialisation drops its absolute position embeddings and class token and learns the student's rotary positions from scratch; the blocks and final norm are copied, and each loaded block reproduces its source on random tokens under full attention. The 6- and 4-layer students take the first 6 and 4 blocks of the world-model trunk, with the deep-supervision taps moved to blocks 1, 2, 4 and 0, 1, 2.

\begin{table*}[h!]
\centering\scriptsize
\caption{Initialisation controls: same architecture (BASE), recipe and 6\,000 steps; only the trunk initialisation (upper block) or the trunk learning rate (lower block) changes. The pilots use their own single-stage window recipe (trunk $10^{-4}$, heads $3{\times}10^{-4}$, 300 frozen-trunk steps), not the staged final recipe of Sec.~\ref{sec:distill}. Composite in window mode and camera mode; minADE6, risk AP and val AUPRC in window mode (val AUPRC on 1\,580 validation streams); long-tail AUROC: benchmark long-tail set, clip maximum of the cold-window probability. VideoMAE, DINO and DINOv2 are single-seed, ImageNet and random two seeds (BASE seed SD of the window composite 0.0019; BASE val AUPRC per seed 0.9307 / 0.9328 / 0.9285, mean 0.9307, so the mean here and the seed-0 value in Table~\ref{tab:init30k} coincide at four decimals). Lower block: window composite at 0.5, 1, 2 and 4 times the recipe trunk learning rate ($10^{-4}$), seed 0; the pre-registered rule picks the lowest trainer validation loss. CNN rows: streaming CNN of Table~\ref{tab:arch}, window mode.}\label{tab:init}
\setlength{\tabcolsep}{3pt}
\resizebox{\textwidth}{!}{\begin{tabular}{llccccccc}
\toprule trunk initialisation & pre-training domain, modality, objective & seeds & composite (window) & composite (camera) & minADE6 & risk AP & val AUPRC & long-tail AUROC\\\midrule
ViT-S, \wm (BASE) & driving, video, JEPA world model & 3 & \textbf{0.6014} & \textbf{0.5800} & \textbf{1.643} & \textbf{0.8305} & \textbf{0.9307} & \textbf{0.919}\\
ViT-S, VideoMAE \cite{videomae} & generic, video, masked reconstruction & 1 & 0.5259 & 0.5102 & 1.900 & 0.7624 & 0.9062 & 0.858\\
ViT-S, DINO \cite{dino} & generic, image, self-distillation & 1 & 0.4738 & 0.4534 & 2.040 & 0.7117 & 0.8697 & 0.823\\
ViT-S, ImageNet \cite{imagenet} & generic, image, supervised & 2 & 0.4726 & 0.4524 & 2.101 & 0.7365 & 0.8764 & 0.807\\
ViT-S, DINOv2 \cite{dinov2} & curated, image, self-distillation & 1 & 0.4314 & 0.4129 & 2.266 & 0.6666 & 0.8382 & 0.785\\
ViT-S, random & none & 2 & 0.4019 & 0.3677 & 2.323 & 0.6159 & 0.7970 & 0.702\\
CNN, ImageNet & generic, image, supervised & 3 & 0.4740 & -- & 2.040 & 0.7083 & 0.8693 & 0.810\\
CNN, random & none & 2 & 0.3432 & -- & 2.972 & 0.5620 & 0.7562 & --\\\midrule
\multicolumn{3}{l}{learning-rate sweep, window composite at LR $\times$0.5 / $\times$1 / $\times$2 / $\times$4} & \multicolumn{6}{l}{}\\
ViT-S, ImageNet & & 1 & \multicolumn{6}{l}{0.4552 / 0.4723 / 0.4631 / 0.4502 (pre-registered pick $\times$4: 0.4502; best $\times$1)}\\
ViT-S, random & & 1 & \multicolumn{6}{l}{0.3909 / 0.3984 / 0.3983 / 0.3687 (pre-registered pick $\times$2: 0.3983; best $\times$1)}\\
ViT-S, \wm (BASE, seed 0) & & 1 & \multicolumn{6}{l}{0.6015 at $\times$1 (not tuned)}\\\bottomrule
\end{tabular}}
\end{table*}

\textbf{The world-model prior, gap sizes.} At the 6\,000-step budget the seed-mean ImageNet gap, 0.094 risk AP, is about the size of the gap from 12 to 4 layers (0.089 AP); on the seed-mean composite it is 0.128 in camera mode (no pre-training 0.212) against 0.084 for the 4-layer recompute and 0.114 for the cached 4-layer student. The depth comparison is a 6\,000-step result that was not repeated at 30\,000 steps. VideoMAE recovers 41\% of the ImageNet gap in window mode and 45\% in camera mode. Two things favour the world model: it was pre-trained with the student's own tubelet embedding and rotary positions, which the public checkpoints are adapted to, and the pilots run 6\,000 steps, about 2\% of the 259\,000-step recipe. The 30\,000-step control is seed 0 in window mode, so the 6\,000-step gap is restated there on seed 0 (0.092 AP) rather than as the 0.094 mean over three world-model and two ImageNet seeds; it narrows from 0.129 to 0.106 composite and from 0.092 to 0.058 risk AP for ImageNet and from 0.076 to 0.067 composite and from 0.064 to 0.039 AP for VideoMAE.

\textbf{The world-model prior, composite view.} The residual between \wm and VideoMAE, 0.0755 window and 0.070 camera-mode composite, is about 40 and 37 times the BASE window-mode seed SD (0.0019) and holds on every in-domain column and on the long-tail AUROC (0.919 against 0.858); VideoMAE's window composite is $+0.052$ over DINO's. The held-out-only composite has six equal-weight terms in window mode, none from the development set: held-out risk AP over the teacher's, validation AUPRC, long-tail AUROC, and zero-shot minADE6 (own speed head), pose ATE and speed error averaged over nuScenes, Argoverse~2 and Waymo, each divided by the BASE seed-0 value. It orders the five initialisations the same way at the top and bottom: \wm 0.997, VideoMAE 0.904, ImageNet 0.865, CNN 0.849, random 0.716, with ImageNet and the CNN swapping places under some weightings (their difference is below the ImageNet seed spread of 0.029). The prior is also sample-efficient (Table~\ref{tab:sampleeff}): with a quarter of the steps the \wm student reaches 93\% of its final composite and is already above every other initialisation at 6\,000 steps. At five times the budget (Table~\ref{tab:init30k}) every initialisation improves in window mode and the ordering holds (window composite 0.641 for the world model against 0.574 for VideoMAE and 0.535 for ImageNet; risk AP 0.834, 0.795 and 0.776); the public initialisations lose more of that gain when they stream: camera-mode minADE6 rises from 2.179 to 2.502~m for VideoMAE and from 2.552 to 2.857~m for ImageNet between the two budgets, against 1.897~m for \wm. With the same ImageNet weights the 28M ViT and the 11.6M streaming CNN reach the same window composite (0.4726 and 0.4740), and DINO and supervised ImageNet are level (0.4738 and 0.4726), so neither the transformer nor the self-supervised objective by itself explains the gap.

\begin{table}[h!]
\centering\scriptsize
\caption{Initialisation control at five times the pilot budget: seed 0, window mode, 6\,000 against 30\,000 steps (warm-up 500, frozen-trunk phase 1\,500, cosine over the whole run; everything else identical). Composite, minADE6 (m), risk AP and val AUPRC in window mode; last column: camera-mode minADE6 (m) of the cached stream. The last two rows give the gaps to the world model in composite and in risk AP (seed 0 at both budgets).}\label{tab:init30k}
\setlength{\tabcolsep}{3pt}
\resizebox{\columnwidth}{!}{\begin{tabular}{lcccccc}
\toprule initialisation & steps & composite & minADE6 & risk AP & val AUPRC & minADE6 cam\\\midrule
ViT-S, \wm & 6k & 0.6015 & 1.624 & 0.8263 & 0.9307 & 1.912\\
ViT-S, \wm & 30k & 0.6407 & 1.536 & 0.8340 & 0.9376 & 1.897\\
ViT-S, VideoMAE & 6k & 0.5259 & 1.900 & 0.7624 & 0.9062 & 2.179\\
ViT-S, VideoMAE & 30k & 0.5736 & 1.729 & 0.7946 & 0.9128 & 2.502\\
ViT-S, ImageNet & 6k & 0.4723 & 2.105 & 0.7344 & 0.8740 & 2.552\\
ViT-S, ImageNet & 30k & 0.5345 & 1.821 & 0.7761 & 0.8944 & 2.857\\\midrule
gap, \wm minus VideoMAE & 6k $\to$ 30k & 0.076 $\to$ 0.067 & & 0.064 $\to$ 0.039 & &\\
gap, \wm minus ImageNet & 6k $\to$ 30k & 0.129 $\to$ 0.106 & & 0.092 $\to$ 0.058 & &\\\bottomrule
\end{tabular}}
\end{table}

\begin{table}[h!]
\centering\scriptsize
\caption{Sample efficiency (seed 0): window composite after a 1\,500-step schedule and after the 6\,000-step schedule.}\label{tab:sampleeff}
\setlength{\tabcolsep}{4pt}
\begin{tabular}{lccc}
\toprule initialisation & 1\,500 steps & 6\,000 steps & ratio\\\midrule
ViT-S, \wm (BASE) & 0.5613 & 0.6015 & 0.933\\
ViT-S, ImageNet & 0.3945 & 0.4723 & 0.835\\
CNN, ImageNet & 0.3932 & 0.4755 & 0.827\\
ViT-S, random & 0.2818 & 0.3984 & 0.707\\\bottomrule
\end{tabular}
\end{table}

\textbf{Learning rate.} The recipe was tuned for the \wm student, so we swept the trunk learning rate for the ImageNet and random initialisations over 0.5 to 4 times the recipe value, with the choice rule registered before the runs. For ImageNet the recipe value is best (0.4723) and the registered rule picks 4$\times$ (0.4502); for random 1$\times$ and 2$\times$ tie (0.3984 and 0.3983). The gap to \wm is 0.13 to 0.20 window composite under either the registered or the best pick, far above the margin registered before the sweep, three BASE seed SDs (0.006), below which the prior would not have counted as surviving the tuning. The learning-rate runs are single-seed, and every non-\wm initialisation learns its rotary position handling from scratch, which \wm, pre-trained with the same position scheme, does not.

\textbf{Out of domain.} Zero-shot on nuScenes, Argoverse~2 and Waymo (own speed head, cluster bootstrap over scenes), the \wm prior beats the ImageNet ViT on nuScenes (minADE6 $+1.29$~m for ImageNet) and Argoverse~2 ($+1.39$~m) and is level on Waymo ($+0.18$ [$-0.23$, $+0.61$]); BASE beats the CNN on nuScenes and Argoverse~2 and is level on Waymo ($-0.07$ [$-0.56$, $+0.40$]). One-frame tubelets generalise better: against BASE they lower minADE6 by 0.83~m [0.35, 1.31] on Argoverse~2 and 0.47~m [0.11, 0.81] on Waymo, on all three seeds, while being worse in domain with the own speed head (chunk99 $+0.66$~m; $+0.08$~m with the GPS/IMU speed, Table~\ref{tab:winmode}) and on nuScenes ($+0.31$~m). That configuration misses the 125~ms budget, so it does not change the deployed choice, but finer temporal tokens are a promising direction for a faster NPU.

\begin{table*}[h!]
\centering\scriptsize
\caption{Seed ranges of the camera-mode rows of Table~\ref{tab:arch}: mean [min, max] over seeds. Risk AP, pose ATE and speed error are cold-clip measures, equal in window and camera mode.}\label{tab:seedrange}
\setlength{\tabcolsep}{5pt}
\resizebox{\textwidth}{!}{\begin{tabular}{lccccc}
\toprule configuration & seeds & risk AP & minADE6 cam (m) & pose ATE (m) & speed err\\\midrule
BASE, cached & 3 & 0.8305 [0.8263, 0.8332] & 1.934 [1.912, 1.959] & 0.2680 [0.2640, 0.2701] & 0.1322 [0.1313, 0.1336]\\
BASE + stage S & 2 & 0.7945 [0.7901, 0.7989] & 1.694 [1.672, 1.716] & 0.2685 [0.2685, 0.2686] & 0.1373 [0.1334, 0.1413]\\
6L cached & 3 & 0.7830 [0.7810, 0.7850] & 2.227 [2.167, 2.260] & 0.2991 [0.2979, 0.3006] & 0.1587 [0.1576, 0.1607]\\
6L cached + stage S & 2 & 0.7440 [0.7432, 0.7449] & 1.915 [1.883, 1.947] & 0.3091 [0.3059, 0.3123] & 0.1664 [0.1637, 0.1691]\\
6L recompute & 3 & 0.7830 [0.7810, 0.7850] & 1.838 [1.820, 1.850] & 0.2991 [0.2979, 0.3006] & 0.1587 [0.1576, 0.1607]\\
4L cached & 2 & 0.7414 [0.7401, 0.7428] & 2.780 [2.653, 2.907] & 0.3267 [0.3254, 0.3280] & 0.1928 [0.1883, 0.1974]\\
4L recompute & 2 & 0.7414 [0.7401, 0.7428] & 2.046 [2.035, 2.057] & 0.3267 [0.3254, 0.3280] & 0.1928 [0.1883, 0.1974]\\
streaming CNN & 3 (2) & 0.7083 [0.6967, 0.7148] & 2.654 [2.599, 2.709] & 0.3666 [0.3625, 0.3743] & 0.1982 [0.1943, 0.2042]\\
streaming CNN + stage S & 2 & 0.7022 [0.7011, 0.7034] & 1.975 [1.960, 1.990] & 0.3825 [0.3756, 0.3894] & 0.2025 [0.1973, 0.2076]\\
one-frame tubelets & 3 (2) & 0.8063 [0.8036, 0.8103] & 2.045 [2.027, 2.064] & 0.2881 [0.2847, 0.2946] & 0.1432 [0.1400, 0.1469]\\\bottomrule
\end{tabular}}
\end{table*}

\textbf{Architecture comparison in detail.} Risk AP, pose ATE and speed error in Table~\ref{tab:arch} are scored on cold clips, where window and camera mode coincide by construction (verified for the 12-, 6- and 4-layer checkpoints); the warm stream's risk cost on the official sets is in Table~\ref{tab:riskdiff}. The cached 6-layer student is 30~ms faster than BASE in the same session (51.2 against 81.4~ms) and worse on every column, with non-overlapping seed ranges (risk AP 0.7830 against 0.8305, camera-mode minADE6 2.227 against 1.934~m); the cached 4-layer student is 40~ms faster and far behind (risk AP 0.7414, minADE6 2.780~m), and at 4 layers the cache costs more trajectory accuracy than its own window recompute (2.046~m) saves in time. The 6-layer window recompute (101.6~ms) is ahead of BASE on camera-mode minADE6 (1.838 against 1.934~m) and behind on the other columns. BASE with stage S (2\,000 extra steps, 8\,000 against 6\,000) is ahead of the 6-layer recompute on all four columns with non-overlapping seed ranges while being faster (80.1 against 101.6~ms); the 6-layer student with stage S (1.915~m) stays behind it on every column. In window mode every other architecture is worse than BASE on every column and paired seed (Table~\ref{tab:winmode}).

\textbf{Window mode, camera mode and stage S.} Window-trained models lose trajectory accuracy when they stream through real history: chunk99 minADE6 rises by 17.7\% for BASE (1.643 to 1.934~m, the same on each of its three seeds within 0.3 points), 17 to 24\% for the 6-layer student, 29 to 43\% for the 4-layer student, 19\% for one-frame tubelets and 27 to 34\% for the CNN, while the \wm models' risk read-out barely moves. Two thousand steps of streaming training (stage S) recover most of the trajectory penalty but cost risk (Table~\ref{tab:stageS}). Paired over the two seeds that received stage S, BASE goes from 1.935 to 1.694~m ($-12.5$\%), held-out risk AP $-0.035$ and validation AUPRC $-0.0169$ [$-0.0245$, $-0.0095$] (the difference of the table's means over three and two seeds is $-0.0164$). This trade-off guided the final recipe: deployed-regime stages with a risk memory and all four heads distilled from the fixed head-refit model (Sec.~\ref{sec:distill}) recover most of the trajectory penalty at a cost in risk. Stage S here is the pilot-scale version of that idea, not the production path. BASE with stage S is better than the 6-layer recompute on all four columns, with non-overlapping seed ranges. The 6-layer student with stage S reaches 1.915~m in camera mode, level with window-trained BASE (1.934~m, overlapping seed ranges) and behind BASE with stage S on every column.

\begin{table}[h!]
\centering\scriptsize
\caption{Stage S (2\,000 streaming-training steps) on the window-trained pilots, seed-matched: camera-mode minADE6 on chunk99 and held-out risk AP before and after, and the camera-mode validation AUPRC difference with its clip bootstrap interval (1\,580 streams).}\label{tab:stageS}
\setlength{\tabcolsep}{3pt}
\resizebox{\columnwidth}{!}{\begin{tabular}{lcccc}
\toprule configuration & seeds & minADE6 cam (m) & risk AP & val AUPRC diff [95\% CI]\\\midrule
BASE, 12 layers & 0, 1 & 1.935 $\to$ 1.694 & 0.8298 $\to$ 0.7945 & $-0.0169$ [$-0.0245$, $-0.0095$]\\
6 layers, cached & 0, 1 & 2.257 $\to$ 1.915 & 0.7821 $\to$ 0.7440 & $-0.0249$ [$-0.0362$, $-0.0140$]\\
streaming CNN & 0, 1 & 2.654 $\to$ 1.975 & 0.7050 $\to$ 0.7022 & $+0.0127$ [$-0.0026$, $+0.0292$]\\
one-frame tubelets & 0, 1 & 2.045 $\to$ 1.721 & 0.8077 $\to$ 0.7619 & $-0.0256$ [$-0.0373$, $-0.0142$]\\\bottomrule
\end{tabular}}
\end{table}

\begin{table}[h!]
\centering\scriptsize
\caption{Window mode (cold 16-frame window, same heads and 6\,000-step recipe), mean over seeds: the four other architectures against BASE. Lower is better for minADE6, pose ATE and speed error; val columns on 1\,580 validation streams (val recall at a fixed 10\% false-positive rate). Every alternative is worse than BASE on every column on every paired seed (BASE seeds 0 to 2; the 4-layer row has two).}\label{tab:winmode}
\setlength{\tabcolsep}{2pt}
\resizebox{\columnwidth}{!}{\begin{tabular}{lcccccccc}
\toprule architecture & seeds & composite & minADE6 & pose ATE & speed err & risk AP & val AUPRC & val recall\\\midrule
BASE, 12 layers & 3 & 0.6014 & 1.6429 & 0.2680 & 0.1322 & 0.8305 & 0.9307 & 0.8073\\
one-frame tubelets & 3 & 0.5719 & 1.7236 & 0.2881 & 0.1432 & 0.8063 & 0.9132 & 0.7543\\
6 layers & 3 & 0.5443 & 1.8382 & 0.2991 & 0.1587 & 0.7830 & 0.9060 & 0.7141\\
4 layers & 2 & 0.4964 & 2.0459 & 0.3267 & 0.1928 & 0.7414 & 0.8718 & 0.6282\\
streaming CNN & 3 & 0.4740 & 2.0398 & 0.3666 & 0.1982 & 0.7083 & 0.8693 & 0.6094\\\bottomrule
\end{tabular}}
\end{table}

\subsection{Risk: the small sets, paired differences and Flash-Lite}\label{app:risk}
\begin{table*}[h!]
\centering\scriptsize
\caption{Collision risk, full version of Table~\ref{tab:risk}: benchmark protocol and official scorer, with 95\% clip-level bootstrap intervals. Kaggle: single-window mAP@TTA (the competition metric) at the official last window and at the last window of the 8~fps sliding grid, then sliding-window AUROC and AP. Long tail: clip-level AUROC, AP and mTTA (s, threshold 0.75), with the fraction of positives alerted before the event in parentheses. Whole window: the student's cold 16-frame pass; cached stream: the two-stream output that runs on the camera. $^{a}$The stream has no official-window cell; it is scored at the last window of its own 8~fps grid, warm from the clip start (Appendix~\ref{app:risk}).}\label{tab:riskfull}
\setlength{\tabcolsep}{4pt}
\resizebox{\textwidth}{!}{\begin{tabular}{lccccccccc}
\toprule & & \multicolumn{2}{c}{Kaggle single window, mAP@TTA} & \multicolumn{2}{c}{Kaggle sliding} & \multicolumn{3}{c}{Long tail}\\
\cmidrule(lr){3-4}\cmidrule(lr){5-6}\cmidrule(lr){7-9}
model & params & official last window & last window, 8 fps grid & AUROC & AP & AUROC & AP & mTTA (alerted)\\\midrule
\teacher (teacher) & 1.04B & 0.949~[0.934,0.962] & 0.931 & 0.907~[0.890,0.922] & 0.898~[0.877,0.918] & 0.994~[0.990,0.998] & 0.995~[0.992,0.998] & 1.51~[1.43,1.59] (0.97)\\
BADAS-2.0 \citebtwo & 300M & 0.940~[0.924,0.954] & 0.930 & 0.894~[0.877,0.911] & 0.885~[0.863,0.907] & 0.993~[0.988,0.997] & 0.994~[0.991,0.997] & 1.31~[1.23,1.39] (0.91)\\
BADAS-2.0-Flash & 86M & 0.941~[0.925,0.955] & 0.931 & 0.898~[0.881,0.915] & 0.887~[0.865,0.908] & 0.989~[0.983,0.994] & 0.990~[0.986,0.994] & 1.42~[1.33,1.51] (0.90)\\
BADAS-2.0-Flash-Lite & 22M & 0.933~[0.917,0.948] & 0.922 & 0.883~[0.864,0.900] & 0.876~[0.852,0.898] & 0.981~[0.972,0.988] & 0.984~[0.978,0.990] & 1.46~[1.36,1.56] (0.86)\\
BADAS-1.0 & 300M & 0.925~[0.907,0.941] & 0.912 & 0.883~[0.866,0.900] & 0.871~[0.849,0.893] & 0.949~[0.934,0.962] & 0.960~[0.950,0.970] & 1.43~[1.33,1.53] (0.86)\\
Cosmos-Reason2 2B, fine-tuned & 2B & 0.889~[0.866,0.912] & 0.836 & 0.808~[0.785,0.831] & 0.778~[0.748,0.810] & 0.926~[0.908,0.943] & 0.941~[0.926,0.954] & 1.10~[0.98,1.23] (0.49)\\\midrule
\textbf{\edge}, whole window & 29.1M & 0.933~[0.917,0.948] & 0.909 & 0.887~[0.869,0.904] & 0.889~[0.869,0.906] & 0.975~[0.965,0.985] & 0.981~[0.974,0.988] & 1.18~[1.11,1.25] (0.88)\\
\textbf{\edge}, cached stream (on camera) & 29.1M & -- & 0.901~[0.879,0.922]$^{a}$ & 0.866~[0.846,0.883] & 0.868~[0.847,0.887] & 0.968~[0.956,0.979] & 0.975~[0.966,0.983] & 0.88~[0.82,0.96] (0.77)\\
\bottomrule
\end{tabular}}
\end{table*}

The sets and metrics of Table~\ref{tab:risk} are those of the \teacher benchmark and its official scorer. DAD \cite{dad} is the benchmark's test split with the family's ego-centric re-annotation: 13 positives in which the recording vehicle is involved and 301 labelled negatives, 314 clips. DoTA \cite{dota} has 327 ego-involved positives and no labelled negatives, DADA-2000 \cite{dada2000} 75 positives and none; for both, the scorer builds a synthetic negative from each positive whose labelled alert time is later than 4.5~s, taking the windows up to 4~s of that clip as a negative clip (40 on DoTA, 38 on DADA-2000). Kaggle has no event time inside its clips, so it carries no mTTA; its single-window protocol scores the one 16-frame window ending at the clip's last frame (the competition's protocol), and the cached stream's single-window cell is its output at the last window of the 8~fps sliding grid, with the clip's preceding video as the stream's history, as on the camera. That window ends 0.09 to 0.21~s (mean 0.15~s) before the clip's last frame; on the same grid the whole-window pass scores 0.909 [0.889, 0.927], the teacher 0.931 [0.913, 0.947], BADAS-2.0 0.930 [0.913, 0.946], Flash 0.931, Flash-Lite 0.922 [0.904, 0.937] and BADAS-1.0 0.912, and the cached stream's mAP@TTA on the full 1\,344-clip test set (672 positive, 672 negative) is 0.901, 0.901 on the public split (667 clips, 334 positive) and 0.905 on the private split (677 clips, 338 positive), with AP 0.939, 0.908 and 0.856 at the 0.5, 1.0 and 1.5~s lead groups. On the sliding protocol the whole-window pass's Kaggle AP of 0.889 is 0.009 below the teacher; the differences to BADAS-2.0 (0.885) and Flash-Lite (0.876) are not significant ($+0.003$ [$-0.011$, $+0.017$] and $+0.012$ [$-0.003$, $+0.027$]), and its AUROC is 0.887 against 0.894 for BADAS-2.0, 0.898 for Flash and 0.883 for Flash-Lite. Table~\ref{tab:risksmall} gives DAD, DoTA and DADA-2000 with intervals; Table~\ref{tab:riskdiff} the paired differences of the student's two read-outs against the teacher, BADAS-2.0 and Flash-Lite. Resampling the long tail by source video instead of by clip moves no interval by more than 0.01. On its own 8~fps grid the cached stream is 0.020 to 0.030 mAP@TTA below the teacher, BADAS-2.0 and Flash-Lite scored at the same window and 0.008 below its own whole-window pass (interval includes zero); set against the others' official-window scores it is 0.032 to 0.048 below. Against Flash-Lite the cached stream is 0.008 AP and 0.018 AUROC lower on Kaggle and 0.009 AP and 0.013 AUROC lower on the long tail (only the Kaggle AP interval, [$-0.023$, $+0.008$], includes zero), and 0.58~s and 0.09 alerted fraction behind in warning. On DAD the cached stream is 0.104 AP below the teacher with an interval that includes zero. The two stream phases of the cached series are exchangeable but jitter: adjacent outputs 0.125~s apart differ by 0.54 to 0.80 logits, more than consecutive outputs of one stream (0.36 to 0.68), and 13\% of long-tail positives are alerted by exactly one stream (Table~\ref{tab:streamab}). Flash-Lite \citebtwo, the smaller competitor, is a 22M-parameter ViT-S, self-supervised on dashcam video and distilled from BADAS-2.0, that attends over 2\,048 tokens (16 frames at 256~px in two-frame tubelets); on the camera NPU it takes 1\,601~ms per window (Table~\ref{tab:npu}).

\begin{table*}[h!]
\centering\scriptsize
\caption{Collision risk on DAD (314 clips, 13 positives), DoTA (327 positives, 40 synthetic negatives) and DADA-2000 (75 positives, 38 synthetic negatives): clip-level AUROC / AP and mTTA (s) with the alerted fraction, 95\% clip-level bootstrap intervals. DAD's intervals are wide and DoTA and DADA-2000 are saturated near 1.}\label{tab:risksmall}
\setlength{\tabcolsep}{3pt}
\resizebox{\textwidth}{!}{\begin{tabular}{lcccccc}
\toprule & \multicolumn{2}{c}{DAD} & \multicolumn{2}{c}{DoTA} & \multicolumn{2}{c}{DADA-2000}\\
\cmidrule(lr){2-3}\cmidrule(lr){4-5}\cmidrule(lr){6-7}
model & AUROC / AP & mTTA (alerted) & AUROC / AP & mTTA (alerted) & AUROC / AP & mTTA (alerted)\\\midrule
\teacher (teacher) & 0.995~[0.986,1.000] / 0.916~[0.801,1.000] & 0.94~[0.74,1.14] (1.00) & 0.991~[0.979,0.999] / 0.999~[0.997,1.000] & 1.42~[1.35,1.49] (0.94) & 0.991~[0.978,1.000] / 0.996~[0.989,1.000] & 1.59~[1.40,1.81] (0.97)\\
BADAS-2.0 & 0.993~[0.982,1.000] / 0.922~[0.807,1.000] & 0.96~[0.71,1.18] (0.92) & 0.991~[0.983,0.998] / 0.999~[0.998,1.000] & 1.28~[1.21,1.36] (0.89) & 0.991~[0.978,1.000] / 0.996~[0.990,1.000] & 1.46~[1.27,1.65] (0.96)\\
BADAS-2.0-Flash & 0.987~[0.972,0.998] / 0.849~[0.692,0.971] & 0.91~[0.64,1.13] (0.92) & 0.985~[0.972,0.996] / 0.998~[0.996,0.999] & 1.30~[1.22,1.38] (0.89) & 0.990~[0.976,0.999] / 0.995~[0.989,0.999] & 1.44~[1.23,1.66] (0.95)\\
BADAS-2.0-Flash-Lite & 0.982~[0.954,1.000] / 0.870~[0.710,1.000] & 1.00~[0.73,1.22] (0.85) & 0.985~[0.973,0.996] / 0.998~[0.997,0.999] & 1.24~[1.16,1.32] (0.89) & 0.981~[0.959,0.998] / 0.992~[0.983,0.999] & 1.53~[1.26,1.86] (0.92)\\
BADAS-1.0 & 0.991~[0.977,1.000] / 0.885~[0.749,1.000] & 0.94~[0.70,1.14] (0.92) & 0.981~[0.966,0.994] / 0.998~[0.996,0.999] & 1.30~[1.23,1.39] (0.88) & 0.977~[0.953,0.996] / 0.989~[0.979,0.998] & 2.00~[1.71,2.34] (0.97)\\
Cosmos-Reason2 2B, fine-tuned & 0.944~[0.877,0.988] / 0.602~[0.395,0.826] & 0.81~[0.49,1.15] (0.85) & 0.983~[0.971,0.993] / 0.998~[0.997,0.999] & 0.97~[0.88,1.07] (0.73) & 0.959~[0.921,0.989] / 0.978~[0.955,0.994] & 1.53~[1.16,1.96] (0.83)\\\midrule
\textbf{\edge}, whole window & 0.988~[0.974,0.997] / 0.832~[0.682,0.962] & 0.72~[0.46,0.97] (0.92) & 0.988~[0.975,0.997] / 0.999~[0.997,1.000] & 1.16~[1.09,1.23] (0.91) & 0.985~[0.965,0.997] / 0.993~[0.984,0.999] & 1.13~[0.99,1.27] (0.92)\\
\textbf{\edge}, cached stream (on camera) & 0.981~[0.960,0.998] / 0.812~[0.649,0.957] & 0.84~[0.58,1.07] (0.77) & 0.984~[0.967,0.996] / 0.998~[0.996,1.000] & 1.02~[0.95,1.09] (0.85) & 0.982~[0.960,0.996] / 0.991~[0.980,0.998] & 1.03~[0.86,1.20] (0.84)\\
\bottomrule
\end{tabular}}
\end{table*}

\begin{table*}[h!]
\centering\scriptsize
\caption{Paired differences (same resampled clips, 95\% interval; $^*$ = interval excludes zero) of the student's read-outs against the teacher, BADAS-2.0 and Flash-Lite, and of the cached stream against the whole-window pass. Kaggle mAP@TTA, first column: the cached stream's own 8~fps grid score against the other model's official-window score (the stream has no official-window cell); same grid: both scored at the last window of the 8~fps sliding grid, the cached stream's own grid (Appendix~\ref{app:risk}).}\label{tab:riskdiff}
\setlength{\tabcolsep}{3pt}
\resizebox{\textwidth}{!}{\begin{tabular}{lcccccccccc}
\toprule difference & mAP@TTA, own 8 fps grid vs official window & mAP@TTA, same grid & Kaggle AP & Kaggle AUROC & long tail AP & long tail AUROC & long tail mTTA (s) & DAD AP & DoTA AP & DADA-2000 AP\\\midrule
cached minus teacher & -0.048~[-0.066,-0.031]$^{*}$ & -0.030~[-0.046,-0.014]$^{*}$ & -0.030~[-0.043,-0.017]$^{*}$ & -0.041~[-0.054,-0.029]$^{*}$ & -0.020~[-0.028,-0.013]$^{*}$ & -0.026~[-0.037,-0.016]$^{*}$ & -0.63~[-0.70,-0.55]$^{*}$ & -0.104~[-0.251,+0.030] & -0.001~[-0.002,+0.000] & -0.005~[-0.015,+0.002]\\
cached minus BADAS-2.0 & -0.039~[-0.058,-0.021]$^{*}$ & -0.029~[-0.045,-0.014]$^{*}$ & -0.017~[-0.031,-0.003]$^{*}$ & -0.029~[-0.042,-0.017]$^{*}$ & -0.019~[-0.027,-0.012]$^{*}$ & -0.025~[-0.036,-0.015]$^{*}$ & -0.42~[-0.50,-0.35]$^{*}$ & -0.110~[-0.271,+0.038] & -0.001~[-0.003,+0.000] & -0.005~[-0.015,+0.002]\\
cached minus Flash-Lite & -0.032~[-0.050,-0.015]$^{*}$ & -0.020~[-0.036,-0.006]$^{*}$ & -0.008~[-0.023,+0.008] & -0.018~[-0.030,-0.006]$^{*}$ & -0.009~[-0.016,-0.003]$^{*}$ & -0.013~[-0.022,-0.004]$^{*}$ & -0.58~[-0.67,-0.49]$^{*}$ & -0.058~[-0.186,+0.051] & -0.000~[-0.002,+0.002] & -0.001~[-0.013,+0.009]\\
cached minus whole window & -0.032~[-0.049,-0.016]$^{*}$ & -0.008~[-0.023,+0.006] & -0.020~[-0.029,-0.012]$^{*}$ & -0.022~[-0.030,-0.014]$^{*}$ & -0.006~[-0.010,-0.002]$^{*}$ & -0.007~[-0.013,-0.002]$^{*}$ & -0.29~[-0.35,-0.24]$^{*}$ & -0.020~[-0.080,+0.045] & -0.001~[-0.001,+0.000] & -0.002~[-0.009,+0.003]\\
whole window minus teacher & -0.016~[-0.027,-0.005]$^{*}$ & -0.021~[-0.036,-0.007]$^{*}$ & -0.009~[-0.020,+0.002] & -0.020~[-0.031,-0.010]$^{*}$ & -0.014~[-0.020,-0.008]$^{*}$ & -0.019~[-0.028,-0.011]$^{*}$ & -0.34~[-0.41,-0.27]$^{*}$ & -0.084~[-0.207,+0.016] & -0.000~[-0.001,+0.000] & -0.003~[-0.008,+0.001]\\
whole window minus BADAS-2.0 & -0.008~[-0.019,+0.005] & -0.021~[-0.036,-0.007]$^{*}$ & +0.003~[-0.011,+0.017] & -0.007~[-0.019,+0.004] & -0.013~[-0.020,-0.008]$^{*}$ & -0.018~[-0.027,-0.009]$^{*}$ & -0.13~[-0.20,-0.07]$^{*}$ & -0.090~[-0.233,+0.041] & -0.000~[-0.002,+0.000] & -0.003~[-0.010,+0.003]\\
whole window minus Flash-Lite & -0.001~[-0.011,+0.010] & -0.012~[-0.026,+0.001] & +0.012~[-0.003,+0.027] & +0.004~[-0.006,+0.015] & -0.003~[-0.008,+0.002] & -0.005~[-0.012,+0.001] & -0.28~[-0.36,-0.21]$^{*}$ & -0.038~[-0.159,+0.068] & +0.000~[-0.001,+0.002] & +0.001~[-0.009,+0.011]\\
\bottomrule
\end{tabular}}
\end{table*}

\begin{table*}[h!]
\centering\scriptsize
\caption{Cached-stream read-out of the deployed lineage before and after each deployed-regime stage (Sec.~\ref{sec:distill}): the heads-refit model (sequence-trained trunk, before the stages), then the three 3\,000-step stages, the last of which is the deployed model (the cached-stream row of Table~\ref{tab:risk}). Same protocol, scorer and bootstrap as Table~\ref{tab:risk} (95\% clip-level intervals, 2\,000 resamples, paired across rows). Kaggle single window: the stream's output at the last window of its 8~fps grid, warm from the clip start. Below the rule: paired differences of the deployed model against each earlier checkpoint ($^*$ = interval excludes zero); the last column's parenthesis is the alerted-fraction difference.}\label{tab:stages}
\setlength{\tabcolsep}{4pt}
\resizebox{\textwidth}{!}{\begin{tabular}{lcccccc}
\toprule & Kaggle single window & \multicolumn{2}{c}{Kaggle sliding} & \multicolumn{3}{c}{Long tail}\\
\cmidrule(lr){2-2}\cmidrule(lr){3-4}\cmidrule(lr){5-7}
checkpoint & mAP@TTA, 8 fps grid & AUROC & AP & AUROC & AP & mTTA (alerted)\\\midrule
heads refit (before the stages) & 0.899~[0.876,0.921] & 0.861~[0.841,0.879] & 0.858~[0.835,0.880] & 0.969~[0.957,0.980] & 0.976~[0.967,0.984] & 0.93~[0.85,1.02] (0.79)\\
+ stage 1 (3k) & 0.902~[0.880,0.922] & 0.864~[0.844,0.882] & 0.865~[0.843,0.885] & 0.968~[0.955,0.979] & 0.975~[0.966,0.983] & 0.85~[0.78,0.93] (0.75)\\
+ stage 2 (3k) & 0.902~[0.880,0.922] & 0.865~[0.846,0.883] & 0.868~[0.846,0.887] & 0.968~[0.955,0.979] & 0.975~[0.966,0.983] & 0.88~[0.82,0.95] (0.76)\\
+ stage 3 (3k) = deployed & 0.901~[0.879,0.922] & 0.866~[0.846,0.883] & 0.868~[0.847,0.887] & 0.968~[0.956,0.979] & 0.975~[0.966,0.983] & 0.88~[0.82,0.96] (0.77)\\\midrule
deployed $-$ heads refit & $+0.002$~[$-0.003$,$+0.007$] & $+0.005$~[$+0.001$,$+0.008$]$^*$ & $+0.010$~[$+0.005$,$+0.015$]$^*$ & $-0.001$~[$-0.003$,$+0.001$] & $-0.001$~[$-0.002$,$+0.001$] & $-0.05$~[$-0.10$,$+0.00$] ($-0.016$$^*$)\\
deployed $-$ stage 1 & $-0.001$~[$-0.003$,$+0.001$] & $+0.002$~[$-0.000$,$+0.003$] & $+0.003$~[$+0.000$,$+0.006$]$^*$ & $+0.001$~[$-0.001$,$+0.002$] & $+0.000$~[$-0.001$,$+0.001$] & $+0.03$~[$+0.01$,$+0.05$]$^*$ ($+0.021$$^*$)\\
deployed $-$ stage 2 & $-0.001$~[$-0.002$,$+0.001$] & $+0.000$~[$-0.001$,$+0.001$] & $+0.001$~[$-0.001$,$+0.002$] & $+0.000$~[$-0.001$,$+0.001$] & $-0.000$~[$-0.001$,$+0.001$] & $+0.00$~[$-0.01$,$+0.01$] ($+0.009$)\\
\bottomrule
\end{tabular}}
\end{table*}

\begin{table*}[h!]
\centering\scriptsize
\caption{One cached stream against two. Stream A and B are the two phases of the deployed model's stored series (every other output, 4~Hz each); two streams is the Table~\ref{tab:risk} cached row. Official scorer; single streams use a 4-window sustained-alert gap (the same 1.0~s); 95\% clip-level bootstrap, 2\,000 resamples, paired on the same clips ($^*$ = interval excludes zero). Agreement: mean absolute logit difference between adjacent outputs of the two streams (0.125~s apart) and between consecutive outputs of one stream (0.25~s apart), and the share of clips whose maximum score differs by more than 0.05.}\label{tab:streamab}
\setlength{\tabcolsep}{4pt}
\resizebox{\textwidth}{!}{\begin{tabular}{lcccccc}
\toprule & \multicolumn{2}{c}{Kaggle sliding} & \multicolumn{4}{c}{Long tail}\\
\cmidrule(lr){2-3}\cmidrule(lr){4-7}
series & AUROC & AP & AUROC & AP & alerted fraction & mTTA (s)\\\midrule
stream A alone (4 Hz) & 0.859~[0.838,0.877] & 0.859~[0.837,0.879] & 0.966~[0.953,0.977] & 0.973~[0.963,0.981] & 0.726~[0.685,0.768] & 0.80~[0.74,0.87]\\
stream B alone (4 Hz) & 0.859~[0.840,0.878] & 0.861~[0.839,0.882] & 0.967~[0.954,0.978] & 0.973~[0.964,0.981] & 0.685~[0.641,0.729] & 0.82~[0.76,0.89]\\
two streams (8 Hz, shipped) & 0.865~[0.846,0.883] & 0.868~[0.847,0.887] & 0.968~[0.956,0.979] & 0.975~[0.966,0.983] & 0.772~[0.733,0.814] & 0.88~[0.82,0.96]\\\midrule
A minus two & $-0.007$~[$-0.013$,$-0.000$]$^{*}$ & $-0.009$~[$-0.016$,$-0.003$]$^{*}$ & $-0.002$~[$-0.006$,$+0.001$] & $-0.003$~[$-0.006$,$+0.000$] & $-0.046$~[$-0.067$,$-0.028$]$^{*}$ & $-0.08$~[$-0.12$,$-0.05$]$^{*}$\\
B minus two & $-0.006$~[$-0.012$,$-0.000$]$^{*}$ & $-0.007$~[$-0.013$,$-0.000$]$^{*}$ & $-0.001$~[$-0.004$,$+0.001$] & $-0.002$~[$-0.004$,$+0.001$] & $-0.087$~[$-0.115$,$-0.062$]$^{*}$ & $-0.06$~[$-0.10$,$-0.03$]$^{*}$\\
A minus B & $-0.000$~[$-0.011$,$+0.009$] & $-0.002$~[$-0.014$,$+0.008$] & $-0.001$~[$-0.006$,$+0.004$] & $-0.001$~[$-0.006$,$+0.004$] & $+0.041$~[$+0.007$,$+0.076$]$^{*}$ & $-0.02$~[$-0.07$,$+0.03$]\\\midrule
agreement & \multicolumn{6}{l}{adjacent A vs B / one stream (logits): Kaggle 0.54 / 0.36, long tail 0.58 / 0.44, DAD 0.59 / 0.46, DoTA 0.80 / 0.68, DADA-2000 0.65 / 0.52; clips with max score differing by more than 0.05: 46.0, 33.8, 30.6, 18.3, 21.3\%}\\
\bottomrule
\end{tabular}}
\end{table*}

\subsection{Trajectory: Alpamayo controls and speed sensitivity}\label{app:traj}
\begin{table*}[h!]
\centering\scriptsize
\caption{Trajectory error, full version of Table~\ref{tab:traj}: error at 6.4~s (m, lower is better), best-of-six (minADE6) / selected path (top-1 ADE). Selected path: the K-way selector's pick for the BADAS models, sample 0 of six for the planners. The \edge rows are the cold window pass; streaming changes the selected path by $+0.10$ and $-0.15$~m (Appendix~\ref{app:traj}). gold-eval-644 is the planners' native camera rig; on nuScenes, Argoverse~2 and Waymo their cells are out of rig, with the datasets' front cameras mapped to their camera slots. CV, CTRV: constant velocity and constant turn rate, at the GPS/IMU speed and yaw rate or at the student's own read-outs (selected path only). $\dagger$ chunk99 is the development set; its planner cells are omitted.}\label{tab:trajfull}
\setlength{\tabcolsep}{4pt}
\resizebox{\textwidth}{!}{\begin{tabular}{llccccc}
\toprule & inputs & gold-eval-644 (native rig) & nuScenes (out of rig) & Argoverse~2 (out of rig) & Waymo (out of rig) & chunk99$^\dagger$\\\midrule
\textbf{\edge}, GPS/IMU speed (primary), window pass & 1 cam, 128 px, speed & 1.26 / 3.50 & 1.14 / 2.92 & 1.22 / 3.03 & 1.01 / 2.96 & 1.18 / 2.70\\
\teacher, GPS/IMU speed & 1 cam, 256 px, speed & 0.93 / 2.70 & 0.90 / 2.62 & 1.01 / 2.87 & 1.00 / 2.73 & 0.93 / 2.30\\
Alpamayo R1 (10B) & 4 cams, 16-pose history & 1.03 / 2.30 & 2.14 / 4.78 & 2.16 / 4.92 & 1.69 / 3.11 & --\\
Alpamayo 1.5 (10B) & 4 cams, 16-pose history & 0.95 / 2.08 & 2.12 / 4.40 & 2.29 / 4.37 & 1.44 / 2.54 & --\\
A2S (34B) & 6 cams, 16-pose history & 0.96 / 2.29 & 2.35 / 5.04 & 1.98 / 4.50 & 1.41 / 2.72 & --\\\midrule
\textbf{\edge}, camera speed (fallback), window pass & 1 cam, 128 px & 2.47 / 5.33 & 1.89 / 4.45 & 1.63 / 3.90 & 4.12 / 6.83 & 2.10 / 4.45\\
\teacher, camera speed & 1 cam, 256 px & 1.27 / 3.31 & 1.22 / 3.21 & 1.44 / 4.28 & 3.19 / 5.19 & 1.36 / 3.06\\
CV, GPS/IMU speed & speed & -- / 6.63 & -- / 3.69 & -- / 4.06 & -- / 3.48 & -- / 5.31\\
CTRV, GPS/IMU speed & speed, yaw rate & -- / 6.23 & -- / 3.54 & -- / 4.12 & -- / 3.31 & -- / 4.84\\
CV, student's own speed & speed head & -- / 8.53 & -- / 5.40 & -- / 6.02 & -- / 7.36 & -- / 6.77\\
CTRV, student's own speed and curvature & speed, pose heads & -- / 8.34 & -- / 5.57 & -- / 5.85 & -- / 7.38 & -- / 6.66\\
\bottomrule
\end{tabular}}
\end{table*}

\begin{table}[h!]
\centering\scriptsize
\caption{Inputs of each trajectory row.}\label{tab:fair}
\setlength{\tabcolsep}{2pt}
\resizebox{\columnwidth}{!}{\begin{tabular}{lll}
\toprule & \edge & Alpamayo R1 / 1.5, A2S\\\midrule
cameras, resolution & 1 front, $128{\times}128$ & 4 / 4 / 6, $320{\times}576$ each\\
frames & 16 at 8~Hz (2~s) & 4 per camera (0.3~s)\\
ego state & 1 speed scalar (GPS/IMU) & 16 ground-truth poses (1.6~s): position,\\
 & & heading, yaw rate, acceleration\\
selection & K-way selector, deterministic & sample 0 of 6, unranked\\
size, latency & 29.1M, 80.1~ms/tick on the camera & 10B / 10B / 34B, 4 to 5~s on an A100\\
training data & no evaluation clip & not trained on gold-eval-644\\\bottomrule
\end{tabular}}
\end{table}

\textbf{Streaming against the window pass.} For the deployed model, the selected-path error while streaming differs from the cold window pass on the same frames by $+0.10$~m [$-0.13$, $+0.35$] on chunk99 and $-0.15$~m [$-0.36$, $+0.05$] on gold-eval-644: no significant difference (not a test of equivalence).

\textbf{Teacher and baselines.} The student trails the teacher on every set, by 0.16 to 0.80~m on the selected path. With its own speed head the selected path is 0.87 to 3.87~m worse, the cost of speed scale (Waymo: the head under-reads by 31\%). Given the same own speed, it still beats constant velocity and constant turn rate on all five sets with paired intervals excluding zero (for example $-0.95$~m against CV on nuScenes); given the GPS/IMU speed it beats both on all five sets (Table~\ref{tab:traj}). The teacher runs at 43~ms per window on an A100.

\textbf{Native rig.} On our gold-eval-644 windows (Table~\ref{tab:traj}) the re-run gives best-of-six 1.03, 0.95 and 0.96~m (R1, 1.5, A2S). On NVIDIA's own 5.1-s windows of the same clips the harness gives best-of-six 0.91, 0.83 and 0.95~m, at the level of their model cards (1.22, 0.916 and 0.911~m on other samples).

\textbf{Out of rig.} The planner cells are a same-machine re-run, and their ``top-1'' is the first of six unranked samples. On nuScenes and Argoverse~2 their selected path errs 4.4 to 5.0~m, constant velocity and constant turn rate 3.5 to 4.1~m, and the student 2.9 to 3.0~m. On Waymo R1 is level with the student ($-0.15$~m [$-0.54$, $+0.24$]) and A2S is level ($+0.24$~m [$-0.13$, $+0.59$]). On nuScenes and Argoverse~2 the planners run outside their native rig, with the datasets' front-facing cameras mapped to their camera slots. There \edge's selected path is more accurate than all three planners, by 1.35 to 2.11~m (nuScenes 1.86, 1.47 and 2.11~m; Argoverse~2 1.90, 1.35 and 1.47~m for R1, 1.5 and A2S), with paired intervals that exclude zero; its best-of-six is also lower. On Waymo Alpamayo 1.5 is better by 0.42~m [0.06, 0.78], R1 and A2S are level. We do not pool across rigs. Four checks support the harness. Replacing every image with grey costs the planners 1.3 to 4.1~m on nuScenes and Argoverse~2, as much as on their native set (1.5 to 2.8~m), so the mapped images are used. Narrowing the native gold-eval-644 cameras to resemble the academic rigs costs 0.84~m (R1) and 0.79~m (1.5), a real but smaller rig effect. Padding nuScenes images to the native angular scale and flattening the native history to the academic convention change nothing measurable. By ground-truth behaviour, the planners' sample 0 errs 4.5 to 5.7~m on steady-speed windows of nuScenes and Argoverse~2, where constant velocity errs 1.3 to 2.1~m, with no lateral or axis flips (sign disagreement on 0 to 9\% of turning windows); gold-eval-644 has 49\% braking windows, where constant velocity fails. All variant runs use one seed (sample-0 seed SD 0.51~m on nuScenes for Alpamayo 1.5), below the differences used as evidence. Alpamayo 2 Edge's published best-of-six (1.27, 1.74, 1.74 and 1.26~m on gold-eval-644, nuScenes, Argoverse~2 and Waymo) is above \edge's on the three out-of-rig sets and within 0.01~m on gold-eval-644 (1.27 against 1.26~m); these are published values on the publisher's own protocol and window sets (gold-eval-644 window set unverified), not a re-run comparison, which is why they are not in Table~\ref{tab:traj}.

\textbf{Selector by ADE.} Table~\ref{tab:selade} gives the picks against the alternatives. With GPS/IMU speed, the K-way pick beats a uniformly random candidate on all eight sets, by 0.64 to 1.86~m with intervals excluding zero, and matches the best-of-six candidate in 17.5 to 24.4\% of windows (chance 16.7\%; above chance on five of eight sets). By the paired intervals the plain mean of the six paths is better than the pick on three sets, level on two (nuScenes, Waymo) and worse on three, so it is not significantly worse on five of eight.

\begin{table*}[h!]
\centering\scriptsize
\caption{Selector by ADE (top-1 ADE at 6.4~s, m, GPS/IMU speed): the K-way pick, the head's own pick, the mean of the six paths, the expected error of a uniformly random candidate and the best-of-six oracle, with the paired differences pick minus mean and pick minus random [95\% cluster bootstrap]. $\dagger$ development set.}\label{tab:selade}
\setlength{\tabcolsep}{4pt}
\resizebox{\textwidth}{!}{\begin{tabular}{lcccccccc}
\toprule set & windows & K-way pick & head's pick & mean of six & random & best of six & pick minus mean & pick minus random\\\midrule
nuScenes & 272 & 2.92 & 2.89 & 2.92 & 4.03 & 1.14 & -0.00 [-0.20, +0.21] & -1.11 [-1.29, -0.92]\\
Argoverse~2 & 150 & 3.03 & 2.92 & 3.61 & 4.89 & 1.22 & -0.58 [-0.89, -0.25] & -1.86 [-2.16, -1.56]\\
AV2 TbV & 532 & 2.97 & 2.85 & 3.35 & 4.45 & 1.17 & -0.39 [-0.56, -0.21] & -1.49 [-1.66, -1.31]\\
Waymo & 404 & 2.96 & 3.03 & 3.00 & 4.08 & 1.01 & -0.04 [-0.20, +0.12] & -1.12 [-1.28, -0.96]\\
gold-eval-644 & 644 & 3.50 & 3.59 & 3.29 & 4.13 & 1.26 & +0.20 [+0.08, +0.32] & -0.64 [-0.75, -0.52]\\
chunk99$^\dagger$ & 1200 & 2.70 & 2.70 & 2.90 & 3.91 & 1.18 & -0.20 [-0.36, -0.05] & -1.22 [-1.35, -1.08]\\
\nx 3D recon & 1076 & 4.84 & 4.89 & 4.43 & 6.30 & 1.65 & +0.41 [+0.25, +0.57] & -1.46 [-1.62, -1.30]\\
\nx manual & 741 & 4.32 & 4.14 & 3.40 & 5.01 & 1.85 & +0.92 [+0.74, +1.11] & -0.69 [-0.87, -0.51]\\\\\bottomrule
\end{tabular}}
\end{table*}

\textbf{Sensitivity to the speed input.} We re-ran the heads on all 5\,019 trajectory windows of the eight sets with the speed perturbed (Table~\ref{tab:perturb}). With Gaussian noise of 0.1~m/s the top-1 error rises by at most 0.03~m; at 0.3~m/s by 0.07 to 0.18~m; with 0.5~s staleness by 0.11 to 0.56~m. The GPS/IMU configuration stays ahead of the camera speed head on every set up to 0.5~m/s noise and 1.0~s staleness; the advantage disappears only near 0.9 to 1.0~m/s noise on Argoverse~2 and the \nxl manual set, where the head is already closest to the truth. For the 2-s pose, 0.1~m/s noise adds at most 0.01~m median ATE.

\begin{table}[h!]
\centering\scriptsize
\caption{Selected-path error (top-1 ADE at 6.4~s, m) under perturbed GPS/IMU speed: exact, Gaussian noise $\sigma$ (m/s), $\pm$3\% bias, staleness (s), and the camera speed head. $\dagger$ development set.}\label{tab:perturb}
\setlength{\tabcolsep}{1.5pt}
\resizebox{\columnwidth}{!}{\begin{tabular}{lccccccccccc}
\toprule set & exact & $\sigma$ 0.1 & $\sigma$ 0.3 & $\sigma$ 0.5 & $\sigma$ 1.0 & $-$3\% & +3\% & 0.1 s & 0.5 s & 1.0 s & camera\\\midrule
gold-eval-644 & 3.497 & 3.498 & 3.614 & 3.758 & 4.335 & 3.428 & 3.863 & 3.575 & 4.055 & 4.728 & 5.333\\
nuScenes & 2.922 & 2.942 & 3.042 & 3.245 & 3.910 & 3.142 & 2.849 & 2.961 & 3.129 & 3.345 & 4.450\\
Argoverse~2 & 3.027 & 3.032 & 3.125 & 3.239 & 3.899 & 3.331 & 2.861 & 3.017 & 3.180 & 3.538 & 3.899\\
AV2 TbV & 2.968 & 2.989 & 3.098 & 3.283 & 3.854 & 3.153 & 2.859 & 3.017 & 3.209 & 3.586 & 4.133\\
Waymo & 2.959 & 2.980 & 3.094 & 3.336 & 3.837 & 2.998 & 3.189 & 3.040 & 3.404 & 3.862 & 6.829\\
\nx 3D recon & 4.843 & 4.867 & 4.958 & 5.128 & 5.788 & 4.771 & 5.390 & 4.922 & 5.122 & 5.582 & 6.596\\
\nx manual & 4.318 & 4.336 & 4.392 & 4.472 & 4.940 & 4.372 & 4.317 & 4.376 & 4.425 & 4.604 & 4.839\\
chunk99$^\dagger$ & 2.697 & 2.719 & 2.875 & 3.082 & 3.799 & 2.876 & 2.957 & 2.727 & 3.022 & 3.606 & 4.445\\\bottomrule
\end{tabular}}
\end{table}

\subsection{Speed, ego pose, long horizon and KITTI}\label{app:pose}
Table~\ref{tab:pose} gives the speed head and the 2-s pose on eight sets. The speed head is a usable metric estimator from 128~px video: its MAE is lower than XVO \cite{xvo}, the best published monocular odometry row, on seven of eight sets, with paired intervals excluding zero on six; on nuScenes (0.945 against 1.006~m/s) the interval includes zero, and on KITTI it is worse. It trails the teacher by 0.05 to 0.60~m/s. On the NVIDIA-native and in-house reconstruction sets the zero-shot XVO fails on scale (4.4 and 8.2~m/s), so the margin there is the baseline's failure rather than the head's accuracy. With GPS/IMU speed the 2-s pose error is 0.107 to 0.190~m and at most 0.04~m above the teacher's with the same input on every set (T GPS column); with the camera speed it is 0.23 to 1.99~m. Camera-only, XVO has the lower 2-s pose error on nuScenes (0.418 against 0.441~m) and KITTI (1.006 against 1.987~m), and UniDepth-V2 with PnP \cite{unidepth} on Waymo (0.517 against 0.795~m) and KITTI (0.728~m). In Sim(3), which fits the scale away, the scale-free methods are competitive on 2-s windows (DPVO 0.012 to 0.034~m on the five academic sets, against 0.031 to 0.063~m for \edge with GPS/IMU speed; last two columns of Table~\ref{tab:pose}).

Over 15-s segments (Table~\ref{tab:long}) the GPS/IMU stitcher reaches 0.80 to 1.13~m median ATE after SE(3) alignment. On the two sets where the teacher's cells use the same presentation of the clips, NVIDIA and the \nxl long set, the camera-only stitcher trails the teacher by 0.40 and 0.64~m after SE(3) alignment (1.46 against 1.06 and 2.89 against 2.25~m), with the interval excluding zero on NVIDIA only; the teacher's AV2 and Waymo cells are not compared. With the scale fitted away, the scale-free methods have the better shape on three of the four sets (DPVO 0.18, 0.47 and 0.93~m on AV2, Waymo and \nxl long against 0.51, 0.60 and 0.95~m for the GPS/IMU stitcher) and the worse shape on NVIDIA (3.51 against 0.44~m); unaligned and after SE(3) their errors are 10 to 50 times larger because they predict no metric scale. On KITTI full drives, GPS/IMU speed lowers the stitcher's translation drift on 7 of 10 drives, but the mean rises from 14.8\% to 15.5\% $t_{\mathrm{rel}}$ because heading drift grows on the long turning drives (drive 07: 10.4 to 20.3~deg per 100~m). The roll-out turns by speed times curvature, and on KITTI the speed head under-reads by 37\%; a plausible mechanism, not tested, is that the curvature is calibrated to the head's low speed on this camera. Dedicated odometry is better on KITTI (7.9 to 9.0\%, quoted from \cite{zerovo,openvo}).

\begin{table*}[h!]
\centering\scriptsize
\caption{Speed MAE (m/s; camera speed head) and 2-s ego pose, median ATE after SE(3) alignment (m). GPS: camera + GPS/IMU speed (T GPS: \teacher with the same speed); cam: camera only (speed head); T: \teacher, camera only; XVO and UD (UniDepth-V2 + PnP \cite{unidepth}): camera only. Last two columns: 2-s ATE after Sim(3) alignment for \edge with GPS/IMU speed and for DPVO \cite{dpvo}.}\label{tab:pose}
\setlength{\tabcolsep}{5pt}
\resizebox{\textwidth}{!}{\begin{tabular}{lccc|cccccc|cc}
\toprule & \multicolumn{3}{c|}{speed MAE} & \multicolumn{6}{c|}{2-s pose ATE, SE(3)} & \multicolumn{2}{c}{Sim(3)}\\
set & \edge & T & XVO & \edge GPS & T GPS & \edge cam & T & XVO & UD & \edge GPS & DPVO\\\midrule
nuScenes & 0.945 & 0.499 & 1.006 & 0.134 & 0.095 & 0.441 & 0.226 & 0.418 & 2.657 & 0.043 & 0.028\\
Argoverse~2 & 0.924 & 0.831 & 2.172 & 0.115 & 0.132 & 0.540 & 0.529 & 1.441 & 1.125 & 0.031 & 0.012\\
AV2 TbV & 1.048 & 0.749 & 1.954 & 0.108 & 0.115 & 0.553 & 0.443 & 1.021 & 0.907 & 0.032 & 0.024\\
Waymo & 1.906 & 1.700 & 2.311 & 0.158 & 0.118 & 0.795 & 0.809 & 0.882 & 0.517 & 0.052 & 0.023\\
KITTI & 3.726 & 3.123 & 2.234 & 0.190 & 0.166 & 1.987 & 1.576 & 1.006 & 0.728 & 0.063 & 0.034\\
NVIDIA native & 0.729 & 0.564 & 4.399 & 0.107 & 0.108 & 0.231 & 0.158 & 1.318 & 2.036 & 0.035 & 0.151\\
\nx 3D recon & 1.258 & 1.085 & 8.246 & 0.148 & 0.142 & 0.544 & 0.453 & 3.824 & 6.759 & 0.051 & 3.419\\
\nx manual & 0.694 & 0.648 & 2.655 & 0.168 & 0.166 & 0.276 & 0.252 & 0.946 & 2.718 & 0.056 & 1.064\\\bottomrule
\end{tabular}}
\end{table*}

\begin{table*}[h!]
\centering\scriptsize
\caption{Long horizon: 15-s segments, median ATE (m) unaligned / after SE(3) / after Sim(3) alignment (Sim(3) fits the scale away, so scale-free methods are compared on shape only), and KITTI full drives 01 to 10, $t_{\mathrm{rel}}$ (\%). Stitcher: chained 2-s pose read-outs. ZeroVO and OpenVO KITTI values are quoted from their releases. \teacher's Sim(3) cells were not computed; its AV2 and Waymo cells use a different presentation of the clips.}\label{tab:long}
\setlength{\tabcolsep}{3pt}
\resizebox{\textwidth}{!}{\begin{tabular}{llccccc}
\toprule & input & NVIDIA & AV2 long & Waymo long & \nx long & KITTI $t_{\mathrm{rel}}$\\\midrule
\edge, stitcher & camera + GPS/IMU speed & 2.29 / 1.04 / 0.44 & 1.57 / 0.80 / 0.51 & 2.11 / 0.88 / 0.60 & 2.55 / 1.13 / 0.95 & 15.5\\
\edge, stitcher & camera only & 3.21 / 1.46 / 0.81 & 3.07 / 1.75 / 1.06 & 12.05 / 6.36 / 1.22 & 5.69 / 2.89 / 1.41 & 14.8\\
\edge, \Pathmodel & camera only & 2.73 / 1.58 / 0.70 & 5.69 / 2.55 / 0.86 & 11.66 / 5.57 / 0.80 & 5.42 / 2.52 / 1.03 & 16.3\\
\teacher, stitcher & camera only & 2.40 / 1.06 / -- & 2.44 / 1.35 / -- & 10.07 / 4.84 / -- & 4.94 / 2.25 / -- & 11.7\\
XVO & camera only & 20.85 / 9.43 / 3.29 & 20.79 / 10.41 / 1.45 & 13.07 / 6.41 / 0.80 & 28.54 / 15.61 / 3.62 & --\\
UniDepth-V2 + PnP & camera only & 26.79 / 10.37 / 5.13 & 9.96 / 5.03 / 1.33 & 4.42 / 2.25 / 0.95 & 53.17 / 20.17 / 9.38 & --\\
DPVO \cite{dpvo} & camera only, scale-free & 65.44 / 36.42 / 3.51 & 39.74 / 22.52 / 0.18 & 45.62 / 24.97 / 0.47 & 80.43 / 46.40 / 0.93 & --\\
VGGT \cite{vggt} & camera only, scale-free & 66.03 / 36.72 / 1.56 & 39.95 / 23.17 / 0.36 & 46.97 / 25.45 / 0.38 & 80.93 / 46.59 / 1.31 & --\\
ZeroVO / OpenVO & camera only & -- & -- & -- & -- & 7.9 / 9.0\\\bottomrule
\end{tabular}}
\end{table*}

\subsection{DCA-Bench and Euro NCAP details}\label{app:plan}
\begin{table}[h!]
\centering\scriptsize
\caption{DCA-Bench open-loop passes (of 100 real crashes on reconstructions, 0.3~m clearance criterion; the primary \edge row uses the reconstruction's ego speed at the cut as GPS/IMU speed, the DCA cells of the other BADAS rows the camera speed as marked; the DCA head's own pick passes 39 with GPS/IMU speed, Table~\ref{tab:selsafe}) and Euro NCAP (356 pairs, 75-degree rig unless noted; every NCAP cell uses the scripted ego speed): score and false-brake rate on the no-crash twins (\%, mean over the three commit instants). Sampled planners: expected passes over six draws, no intervals.}\label{tab:plan}
\setlength{\tabcolsep}{3pt}
\resizebox{\columnwidth}{!}{\begin{tabular}{lccc}
\toprule & DCA passes & NCAP score & false brake (\%)\\\midrule
full brake 6~m/s$^2$ (control) & 98 & 1.000 & 100.0\\
recorded driver (reference) & 45 & -- & --\\
\textbf{\edge}, K-way pick, GPS/IMU speed (primary) & 42 & 0.143 & 0.0\\
\textbf{\edge}, K-way pick & 45 (camera speed) & -- & --\\
\textbf{\edge}, head's own pick & 40 (camera speed) & 0.146 & 0.0\\
\teacher, K-way pick & 54 (camera speed) & 0.296 (+ 20-pose history) & 0.0\\
Alpamayo R1 (10B) & 20.0 & 0.116 & 0.0\\
Alpamayo 1.5 & 11.3 & 0.171 & 0.4\\
A2S (34B; NCAP: 6 cameras) & 19.5 & 0.202 & 0.3\\
Qwen-Drive \cite{qwendrive} (rl) & 12 & 0.005 & 41.3\\
SimWAM \cite{simwam} (rl) & 11 & 0.030 & 59.6\\\bottomrule
\end{tabular}}
\end{table}

\textbf{Setting.} Both benchmarks score one emitted plan per scenario, open loop. On DCA-Bench the reconstruction supplies the road users' boxes for the 4~s after the cut. The external planners receive the front video only (a rig mismatch) and their ego history from the reconstruction; their pass counts are expected values over six draws (20.0, 11.3 and 19.5 for Alpamayo R1, 1.5 and A2S), means without intervals. On Euro NCAP, esmini replays the published OpenSCENARIO files and CARLA renders the video for each rig, a single 75-degree dashcam or three 60-degree cameras stitched to a 150-degree cylinder, both at 256~px. The BADAS models read the rendered frames and the scripted ego speed, and each external planner reads its own rig rendered for it. The score is the share of standard-scheme points held over three commit instants.

\textbf{DCA-Bench} clips come from a documented funnel: 284 Kaggle test positives mapped to internal ids, 273 that resolve to an internal video, 157 reconstructed in a first round plus 31 in a retry round (188), 103 kept on the render by review, 2 dropped as present in a trajectory-training split of that benchmark's own corpus (101), 4 dropped after annotation (a reconstruction ending at the impact, two ego reconstructions that do not follow the video, one hazard still missing after rework; 97), and 3 added from never-reviewed test reconstructions, annotated (100); the mapping from the 672 test positives to the 284 with an internal source id is not documented in the benchmark records. Cuts lie 0.4 to 4.5~s before the labelled event (median 1.2~s), where a 6~m/s$^2$ brake along the recorded path still avoids the crash; one review-admitted clip has its cut 4.5~s before the event and two exactly 4.0~s, and the scored window is always the 4~s after the cut on the reconstruction clock (shorter on 7 clips whose reconstruction ends sooner), the label setting only the clock origin. Of the cuts, 53 were found by a mining step that ignores the model's alert and kept by the reviewer, 33 were placed by a reviewer after an alert-aware rule rejected the clip and 14 were proposed by that rule and kept on review; the benchmark record does not name which model's alert the cut-placement rule used and does not say whether the reviewer placements were blind to it. Every clip was reviewed twice on the render, and the roster was frozen and hash-pinned before the student was trained. The ego box is $4.5{\times}1.9$~m and dying tracks are carried 0.5~s at constant velocity. The recorded driver passes 45 clips, but these are near-contacts at reconstruction level, not avoided crashes: the recorded track comes within a median 0.60~m of another road user (30 within 1~m, 17 within 0.5~m), so the driver row is a reference, not an oracle. Table~\ref{tab:dcaoverlap} gives the per-clip overlap of each variant with the driver: the K-way pick and the driver overlap on 23 clips and each passes about 20 the other fails (of the 55 clips the driver fails the pick passes 19 (0.35 [0.22, 0.49]), the fixed slowest candidate 27 and the mean of six 9; McNemar $p{=}0.76$), and the pick's passes are not significantly concentrated on the clips the driver passes (Fisher $p{=}0.11$). Full braking passes 98; the two failures are high-speed clips (20.5 and 21.8~m/s). The Kaggle clips carry no speed channel, so the published DCA rows of every BADAS model use the camera speed. The primary \edge configuration uses the reconstruction's ego speed at the cut as its GPS/IMU speed (same clips, frames and forward pass) and it passes 42 (6 against 9 discordant, $p{=}0.61$ against the camera-speed 45, a within-model sensitivity). The like-for-like comparison with the teacher's camera-speed 54 is 45 against 54 ($p{=}0.16$ at $n{=}100$, 12 against 21 discordant clips); every external planner passes at most 20.0 in expectation over six draws (the suite holds no paired intervals for the planner rows) and receives the front video only and a reconstructed ego history. \textbf{Euro NCAP}: plans are driven through a kinematic model with the scripted ego speed (the GPS/IMU-equivalent input); every pair is played twice with the same ego script and camera path, once as written and once with the hazard removed. The score is the share of the Euro NCAP standard-scheme points a row holds out of the 29.41 available, averaged over three commit instants (0.5, 0.25 and 0~s before the last instant at which a 6~m/s$^2$ brake still avoids the target). The score does not penalise unnecessary braking, so we also report the false-brake rate on the no-crash twins (mean deceleration above 3.5~m/s$^2$ over any 0.5~s, or a lateral escape). The teacher's NCAP row also uses a 20-pose history.

\begin{table*}[h!]
\centering\scriptsize
\caption{DCA-Bench (GPS/IMU speed, 0.3~m contact criterion, 4~s horizon): per-clip overlap of each planning variant with the recorded driver (45 pass / 55 fail). Passes on the 55 clips the recorded driver fails and on the 45 it passes, with exact 95\% Clopper-Pearson intervals of the rate; the $2{\times}2$ counts; exact McNemar $p$ on the discordant clips and Fisher's exact $p$ for association with the driver's passes.}\label{tab:dcaoverlap}
\setlength{\tabcolsep}{6pt}
\resizebox{\textwidth}{!}{\begin{tabular}{lcccccccc}
\toprule variant & passes & on driver-fail (55) & on driver-pass (45) & both & variant only & driver only & McNemar $p$ & Fisher $p$\\\midrule
K-way pick & 42 & 19 [0.22,0.49] & 23 [0.36,0.66] & 23 & 19 & 22 & 0.76 & 0.11\\
fixed slowest candidate (index 1) & 59 & 27 [0.35,0.63] & 32 [0.56,0.84] & 32 & 27 & 13 & 0.038 & 0.04\\
mean of six & 21 & 9 [0.08,0.29] & 12 [0.15,0.42] & 12 & 9 & 33 & 0.00027 & 0.23\\
head's own pick & 39 & 18 [0.21,0.47] & 21 [0.32,0.62] & 21 & 18 & 24 & 0.44 & 0.22\\
\bottomrule
\end{tabular}}
\end{table*}

\subsection{Selector versus mean: full results}\label{app:selsafe}
All rows use GPS/IMU speed (the DCA camera-speed result is 45 against 28 passes for the pick and the mean, 20 against 3 discordant clips). The DCA-Bench difference is $+21$ points [$+13$, $+30$] (22 against 1 discordant clips, $p{=}5.7{\times}10^{-6}$); on Euro NCAP the pick passes more pairs than the mean at every commit instant on both rigs ($p<2{\times}10^{-4}$), with at most 1.1\% false brakes at any commit instant for every deployable variant (pick, head's pick and mean of six on both rigs). The pick and the head's own pick are not separable (DCA 42 against 39 with GPS/IMU speed, $p{=}0.25$). On nuScenes (recorded road users do not react to the plan, so a collision means leaving the recorded corridor) the difference is not significant and the point estimate favours the mean: 13.6\% against 9.6\% corridor exits ($+4.0$ points [$-0.4$, $+8.1$], $p{=}0.09$), with no slice significant. Median minimum clearance is 0.00~m for every deployable plan on DCA-Bench and on the NCAP crash twins, so clearance does not separate the plans. The fixed slowest candidate alone passes more than the pick (59 against 42 DCA clips, 125 and 103 against 71 and 67 NCAP pairs) and holds more NCAP points (0.221 and 0.298 against 0.143 and 0.169; pick minus slowest $-0.078$ [$-0.097$, $-0.062$] and $-0.129$ [$-0.150$, $-0.107$]) at a higher false-brake rate at the first commit instant (14.0\% and 1.4\% of the 150- and 75-degree no-crash twins against 1.1\% and 0.0\% for the pick; means over the three instants 9.9 and 0.6\% against 0.6 and 0.0\%), and on nuScenes it leaves the recorded corridor on 32.0\% of windows against 13.6\% for the pick (6 against 56 discordant windows, $p{=}3{\times}10^{-11}$; cut-in slice 45.7\% against 23.9\%, $p{=}0.006$); the fastest candidate leaves it on 16.5\% and holds 0.010 and 0.008 points. The slowest candidate is a reference point, not a planner. Table~\ref{tab:brake} gives the ordinary-driving braking: over-braking is a plan more than 5~m short of the recorded driver at 3~s. With GPS/IMU speed the K-way pick over-brakes on 5.1\% [2.6, 7.7] of nuScenes windows, 1.1\% of gold-eval-644, 6.0\% of Argoverse~2 sensor, 8.8\% [6.4, 11.3] of Argoverse~2 TbV, 2.0\% of Waymo and 2.1\% of chunk99, with a mean planned deceleration within about 0.2~m/s$^2$ of the driver's on every set; the slowest fixed candidate over-brakes on 43\% of nuScenes windows and 56 to 68\% on Argoverse~2. Only Argoverse~2 TbV crosses the pre-registered 5\% lower bound for the pick, and there the head's pick (7.5\%) and the mean of six (7.3\%) cross it too, a property of the candidate set on that data (30\% of its windows are near-stationary). The camera speed doubles both the over- and the under-braking share on nuScenes (10.3 and 15.1\%), a speed-scale error rather than braking behaviour.

\begin{table}[h!]
\centering\scriptsize
\caption{Selected path against averaged paths on safety benchmarks, GPS/IMU speed. DCA-Bench passes of 100; Euro NCAP pairs passed at 0.5~s before the last chance on the 75- / 150-degree rigs and points held on the 75-degree rig; nuScenes open-loop corridor exits, the plan meeting a recorded road user who does not react (272 windows). Lower rows are references, not planners. The oracle's NCAP points are those of the per-pair best band, which the slowest candidate attains on every pair, so the two rows share the points cell; the oracle's pairs count the most favourable reading (some candidate avoids the crash twin and some leaves the no-crash twin alone). Per-instant and per-slice detail: Table~\ref{tab:selsafefull}.}\label{tab:selsafe}
\setlength{\tabcolsep}{2pt}
\resizebox{\columnwidth}{!}{\begin{tabular}{lcccc}
\toprule plan & DCA passes & NCAP pairs 75 / 150 & NCAP points & nuScenes corridor exit \%\\\midrule
\textbf{\edge}, K-way pick & 42 & 71 / 67 & 0.143 & 13.6\\
head's own pick, GPS/IMU speed & 39 & 73 / 61 & 0.146 & 15.1\\
mean of six paths & 21 & 15 / 14 & 0.046 & 9.6\\
selector-weighted mean & 26 & 23 / 31 & 0.070 & 11.8\\\midrule
random candidate (expected) & 26.3 & 31.0 / 28.3 & 0.074 & 17.5\\
fastest fixed candidate & 8 & 1 / 0 & 0.010 & 16.5\\
slowest fixed candidate & 59 & 125 / 103 & 0.221 & 32.0\\
oracle best of six & 60 & 130 / 143 & 0.221 & 0.0\\\bottomrule
\end{tabular}}
\end{table}

\begin{table}[h!]
\centering\scriptsize
\caption{Selector against mean, detail. Euro NCAP pairs passed at 0.5 / 0.25 / 0~s before the last chance, K-way pick minus mean of six [95\% CI], and false-brake rate (\%) on the no-crash twins at the three instants; then the points held by the K-way pick and the slowest fixed candidate at each instant with their means, and the slowest candidate's false-brake rates. nuScenes corridor exit \% by slice, K-way pick against mean of six, McNemar $p$.}\label{tab:selsafefull}
\setlength{\tabcolsep}{2pt}
\resizebox{\columnwidth}{!}{\begin{tabular}{llll}
\toprule Euro NCAP & K-way / mean, pairs passed & difference [95\% CI] & false brake, K-way / mean\\\midrule
75-degree rig & 71 / 15, 41 / 4, 16 / 0 & +56 [43, 70], +37 [25, 50], +16 [9, 24] & 0.0 / 0.0 / 0.0, 0.0 / 0.0 / 0.0\\
150-degree rig & 67 / 14, 56 / 1, 15 / 1 & +53 [41, 67], +55 [42, 69], +14 [7, 21] & 1.1 / 0.6 / 0.0, 0.6 / 0.3 / 0.0\\\midrule
points held & K-way / slowest at 0.5 / 0.25 / 0~s & mean, K-way / slowest & false brake, slowest\\\midrule
75-degree rig & 0.179 / 0.308, 0.152 / 0.218, 0.099 / 0.138 & 0.143 / 0.221 & 1.4 / 0.0 / 0.3 (mean 0.6)\\
150-degree rig & 0.214 / 0.508, 0.202 / 0.277, 0.092 / 0.109 & 0.169 / 0.298 & 14.0 / 10.4 / 5.3 (mean 9.9)\\\midrule
nuScenes slice & windows & K-way / mean corridor exit \% & McNemar $p$\\\midrule
all & 272 & 13.6 / 9.6 & 0.09\\
braking & 30 & 13.3 / 3.3 & 0.38\\
lead closing & 39 & 12.8 / 17.9 & 0.69\\
cut-in & 46 & 23.9 / 19.6 & 0.79\\\bottomrule
\end{tabular}}
\end{table}

\begin{table}[h!]
\centering\scriptsize
\caption{Braking on ordinary driving, GPS/IMU speed, open loop: mean planned deceleration over the first 3~s (m/s$^2$, positive = slowing), share of windows where the plan is more than 5~m short of the recorded driver at 3~s (over-braking, \%) and median 3-s distance minus the driver's (m); window bootstrap, 4\,000 resamples. Fixed candidate indices exist on nuScenes only; elsewhere the per-window slowest of six is the reference.}\label{tab:brake}
\setlength{\tabcolsep}{3pt}
\resizebox{\columnwidth}{!}{\begin{tabular}{llccc}
\toprule set & plan & decel. & over-braking & $d_3$ minus driver\\\midrule
nuScenes (272) & K-way pick & 0.15~[0.08,0.21] & 5.1~[2.6,7.7] & $-0.71$~[$-0.98$,$-0.43$]\\
nuScenes & head's own pick & 0.11~[0.05,0.17] & 5.1~[2.6,7.7] & $-0.65$~[$-0.92$,$-0.28$]\\
nuScenes & mean of six & 0.16~[0.10,0.22] & 3.7~[1.5,5.9] & $-1.08$~[$-1.29$,$-0.82$]\\
nuScenes & fixed candidate 1 (slowest) & 0.93~[0.86,1.00] & 43.0~[36.8,48.9] & $-4.67$~[$-4.96$,$-4.28$]\\
nuScenes & fixed candidate 5 (fastest) & $-0.56$~[$-0.62$,$-0.50$] & 0.0 & 2.06~[1.80,2.49]\\
nuScenes & recorded driver & $-0.04$~[$-0.10$,0.03] & 0 & 0\\\midrule
gold-eval-644 (644) & K-way pick & 0.33~[0.27,0.38] & 1.1~[0.3,2.0] & 0.24~[0.06,0.49]\\
gold-eval-644 & mean of six & 0.29~[0.24,0.33] & 0.5~[0.0,1.1] & 0.76~[0.62,0.91]\\
gold-eval-644 & slowest of six (per window) & 0.93~[0.88,0.99] & 9.2~[7.0,11.5] & $-1.59$~[$-1.79$,$-1.36$]\\
gold-eval-644 & recorded driver & 0.52~[0.45,0.58] & 0 & 0\\\midrule
AV2 sensor (150) & K-way pick & 0.21~[0.11,0.32] & 6.0~[2.7,10.0] & $-0.63$~[$-1.01$,$-0.39$]\\
AV2 sensor & mean of six & 0.32~[0.23,0.40] & 7.3~[3.3,11.3] & $-1.53$~[$-1.95$,$-1.18$]\\
AV2 sensor & slowest of six (per window) & 1.32~[1.20,1.45] & 68.0~[60.7,75.3] & $-6.83$~[$-7.56$,$-6.30$]\\
AV2 sensor & recorded driver & $-0.01$~[$-0.12$,0.10] & 0 & 0\\\midrule
AV2 TbV (532) & K-way pick & 0.21~[0.17,0.27] & 8.8~[6.4,11.3] & $-0.50$~[$-0.74$,$-0.28$]\\
AV2 TbV & mean of six & 0.22~[0.18,0.27] & 7.3~[5.1,9.6] & $-1.04$~[$-1.30$,$-0.69$]\\
AV2 TbV & slowest of six (per window) & 1.09~[1.02,1.17] & 56.0~[51.7,60.3] & $-5.87$~[$-6.38$,$-5.33$]\\
AV2 TbV & recorded driver & $-0.01$~[$-0.06$,0.05] & 0 & 0\\\midrule
Waymo (404) & K-way pick & $-0.02$~[$-0.06$,0.02] & 2.0~[0.7,3.5] & 0.10~[0.01,0.31]\\
Waymo & mean of six & 0.00~[$-0.03$,0.04] & 3.5~[1.7,5.4] & 0.33~[0.15,0.40]\\
Waymo & slowest of six (per window) & 0.72~[0.67,0.78] & 25.2~[21.0,29.5] & $-3.02$~[$-3.33$,$-2.48$]\\
Waymo & recorded driver & 0.04~[$-0.02$,0.10] & 0 & 0\\\midrule
chunk99$^\dagger$ (1200) & K-way pick & 0.08~[0.04,0.13] & 2.1~[1.3,2.9] & 0.02~[$-0.04$,0.11]\\
chunk99$^\dagger$ & mean of six & 0.10~[0.07,0.14] & 1.7~[1.0,2.4] & 0.15~[0.03,0.33]\\
chunk99$^\dagger$ & slowest of six (per window) & 0.81~[0.77,0.85] & 19.5~[17.2,21.8] & $-2.85$~[$-3.00$,$-2.70$]\\
chunk99$^\dagger$ & recorded driver & 0.11~[0.06,0.15] & 0 & 0\\
\bottomrule
\end{tabular}}
\end{table}

\subsection{Deployment details: NPU timing, int8, Jetson setup}\label{app:deploy}
\begin{table}[h!]
\centering\scriptsize
\caption{Median ms per 16-frame window pass, TensorRT FP16, the same 500 videos; teacher 256~px, student 128~px; power modes in Appendix~\ref{app:deploy}.}\label{tab:jet}
\setlength{\tabcolsep}{3pt}
\resizebox{\columnwidth}{!}{\begin{tabular}{lccc}
\toprule & AGX Thor & AGX Orin & Orin Nano\\\midrule
\teacher (teacher, 1.04B) & 74.9 & 228.8 & 676.5\\
\textbf{\edge} (student) & 8.3 & 15.0 & 24.9\\
ratio & 9.0$\times$ & 15.3$\times$ & 27.2$\times$\\\bottomrule
\end{tabular}}
\end{table}

\textbf{Timing sessions.} The cached tick was timed on the same unit in the three documented one-hour runs (80.79, 80.58 and 80.59~ms median; Sec.~\ref{sec:deploy}), in the session that also timed the window pass (80.1~ms median (p95 81.9, worst 102.6 at a stream start), 68.6~ms of it on the NPU, against 184.2~ms of NPU time and 185.4~ms per pass including copies for the full window with the same heads), in the 330-s run with \pathmodel and the alert logic (2\,640 ticks, none over 125~ms; 80.1~ms with NPU 68.5, selector 10.2 and ring with risk memory 1.3~ms, 95.3~ms on the ticks that also run \pathmodel; the tick statistics in every session are for the NPU tick with selector and copies, \pathmodel ticks are reported beside them, and both series stay under 125~ms; device outputs match a floating-point reference to a maximum risk-logit difference of 0.039 with the same trajectory pick on every output), in the session that timed the 6- and 4-layer ticks (12-layer reference 81.4~ms, below) and in the int8 session (81.2~ms, Table~\ref{tab:int8}); the research-latency session timed the recompute, CNN and one-frame rows of Table~\ref{tab:npu}. The cached step saves less than the 8$\times$ token reduction because the new tokens still attend to 448 cached ones and fixed per-graph costs remain. The 6- and 4-layer cached ticks (51.2 and 41.2~ms) were timed in the deployed two-stream loop of the same harness, with the 12-layer tick re-timed in that session at 81.4~ms. Taking the NPU part of those ticks (81.4, 51.2 and 41.2~ms minus the 10.1 to 10.2~ms CPU selector and the 0.6 to 1.3~ms ring and memory: 70.0, 40.3 and 30.3~ms), the cached tick costs about 5~ms of NPU time per trunk layer, against 13.9~ms per layer for the window recompute, and the fixed NPU part (embedding, heads, I/O) is about 10~ms; the CPU selector comes on top of the NPU time. The tick graph needs 57.0~MB of NPU weights and 12.9~MB of internal buffers per stream context, and the runtime opens two contexts: opening them takes 190~MB of available memory, the process peaks at 338~MB resident on the 1~GB board over the one-hour run, and available memory never fell below 442~MB.

\textbf{int8.} Post-training w8a8 quantisation (per-channel weights, 16 calibration clips; accuracy of the simulated int8 graph on 8 held-out clips against fp32) does not let a recompute replace the cache (Table~\ref{tab:int8}). The 12-layer window is still 153.1~ms in int8. The 8-layer window fits (105.3~ms, mask constant replaced), but its risk logit errs by about one logit on average and its pose head is broken; the main int8 failure of the window graphs is the large constant of the causal mask, and replacing it removes most of the risk error of the 12-layer window but not the pose error. The cached tick quantises best and gains more than the window graph (54.5 against 81.2~ms in the same session, 1.49$\times$; the 12-layer window 187.2 to 153.1~ms, 1.22$\times$), with a risk error of 0.72 logits on average, about 50 times the fp16 error. The toolkit's hybrid quantisation failed on both graph types, and quantisation-aware training was not run.

\begin{table}[h!]
\centering\scriptsize
\caption{int8 (w8a8, post-training) on the camera NPU: median ms per pass and outputs over 125~ms in a 320-s run (fp16 controls re-timed in the same session; this benchmark fills the tick's state at full context, hence 81.2 rather than the deployed 80.1~ms), and accuracy against fp32 on 8 held-out clips: risk-logit error mean / max, trajectory pick agreement, minimum pose cosine. Mask $-30$: causal-mask constant replaced (identical in fp32). Cached tick: KL calibration; pose cosine is the range over three calibrations.}\label{tab:int8}
\setlength{\tabcolsep}{2pt}
\resizebox{\columnwidth}{!}{\begin{tabular}{lcccccc}
\toprule graph & precision & ms & $>$125~ms & risk error & pick agree & pose cos\\\midrule
12L window & fp16 & 187.2 & all & -- & -- & --\\
12L window & int8 & 153.1 & all & 3.95 / 7.02 & 0.625 & $-0.966$\\
12L window, mask $-30$ & int8 & 153.4 & all & 0.24 / 0.81 & 0.875 & 0.309\\
8L window, mask $-30$ & int8 & 105.3 & none & 1.04 / 3.19 & 0.75 & 0.27\\
cached tick & fp16 & 81.2 & none & -- & -- & --\\
cached tick (best calibration) & int8 & 54.5 & none & 0.72 / 1.38 & 1.0 & 0.875-0.959\\\bottomrule
\end{tabular}}
\end{table}

\textbf{Sustained run.} The \edge tick takes 80.8~ms median over the first documented one-hour run and 80.6~ms in each of its two repeats; the 320 to 330-s sessions that timed the alternatives measured it at 80.1 to 81.4~ms, and each table carries its own session's value. \Pathmodel runs on every second output of the first stream (one output in four, 2~Hz, counted from that stream's first output after a restart); those ticks are reported separately. The tick excludes the ISP, capture and decode stages. The hour ran with the recorder off, the camera's own Wi-Fi link up, default clocks and a bench supply. The loop was fed pre-made patch tensors: a 40-s clip preprocessed once into 319 two-frame tubelets, held in RAM and looped, with frames released on a 125~ms clock. Each pass of the clip restarts both streams cold, 182 restarts in all, and a stream outputs from its eighth tubelet after a restart, so 1\,274 of the 28\,800 ticks have no output and the 27\,526 outputs are the rest; nothing else was excluded. No tick exceeded 125~ms, with or without \pathmodel's step. The NPU tick with selector and copies had median 80.79~ms, p95 83.42, p99 84.19 and worst 112.65~ms at the cold start, and the ticks that also ran \pathmodel (6\,949) median 96.54~ms and worst 104.83; the per-five-minute medians stayed within 80.64 to 80.90~ms as the CPU warmed from 41 to 55~$^\circ$C. The CPU stayed at its 1\,608~MHz maximum from the first minute and the NPU clock at 594~MHz throughout. Over the hour the device risk logits matched the floating-point reference to a mean absolute difference of 0.0144 (maximum 0.0386). The teacher does not fit the camera's 1~GB board, and Flash-Lite, the smaller risk model at 256~px, takes 1.6~s per window there.

\textbf{Preprocessing and frame-to-alert latency.} On the board's CPU, the conversion of a captured frame to the model's $128{\times}128$ input (NV12 to RGB, resize, normalisation) takes 38.9~ms per 1080p frame, 17.5~ms per 720p frame and 5.7~ms per 360p frame; frames are processed on arrival in parallel with the NPU, so only the tubelet-completing frame adds latency. Frame to alert is therefore a computed lower bound: about 86.5~ms median from the ISP's 360p channel and 119.7~ms from a 1080p stream, plus the ISP's own capture and scaling time, which sits inside the recorder and was not measured.

\textbf{Power.} At the camera's 13.8~V input the whole board drew 2.92~W mean over the first documented hour and 2.860~W over the second repeat (1~Hz log, range 1.7 to 3.7~W). Against each run's own Wi-Fi-on idle (1.68~W before the first hour, 1.761~W around the second; 1.44~W with Wi-Fi off) the energy per output is 0.365 and 0.357~J for the whole board and 0.155 and 0.137~J above idle.

\textbf{Sustained run and power, further detail.} \Pathmodel runs on every second output of the first stream from its first output after each restart, 77 per 40-s pass of 305 outputs: 90 full passes and 19 steps of the partial pass give the 6\,949 of 27\,526 outputs over the hour. On those 6\,949 ticks the combined median was 96.54~ms (p99 101.79, worst 104.83). The two repeats of the hour gave 80.58 and 80.59~ms median (p95 83.31 and 83.25, p99 83.82 in both, worst 105.98 and 105.94~ms at the cold start), none over 125~ms, path-model ticks 96.14 and 96.02~ms median, the CPU from 41 to 54 and 42 to 54~$^\circ$C with both clocks flat, and all-core CPU utilisation of 40.7\% and 40.6\% mean over the hour (maximum 41.8 and 42.0\%, busiest core peak 70\% in both). No ambient sensor was available: the camera's idle CPU temperature, 38.7 to 40.0~$^\circ$C after about a day idle before the first repeat and 40.9~$^\circ$C at the end of the ten-minute idle baseline before the second, bounds the ambient from above, and the supply held 13.80~V in constant-voltage mode. Power was logged at 1~Hz at the camera's 13.8~V bench supply, so the energy per output is an hourly mean, not a per-tick measurement. First hour: 2.92~W mean against its own Wi-Fi-on idle of 1.68~W measured just before the run (1.44~W with Wi-Fi off), $(2.92-1.68)/8 = 0.155$~J per output above idle and $0.37$~J for the whole board. Second repeat, logged over the whole hour with ten-minute idle baselines on both sides: 2.860~W mean (minimum 1.697, maximum 3.698), 1.704~W idle before and 1.818~W after, 1.761~W as its Wi-Fi-on reference, $2.860/8 = 0.357$~J per output and $(2.860-1.761)/8 = 0.137$~J above idle. In both hours the draw cycles between about 2.0 and 3.4~W over roughly 40 minutes while the Wi-Fi link, the supply's constant-voltage mode, the CPU and NPU clocks, CPU utilisation and tick latency stay flat and the idle baselines sit at 1.70~W; its phase differs between runs, so it is a board-side power state that the kernel does not expose, and separating it needs a rail-level monitor that this unit does not carry.

\textbf{Jetson setup.} Table~\ref{tab:jet} gives median TensorRT FP16 latency per prediction on three Jetson modules, for the full 16-frame window pass of the teacher and the student (the cached step is timed on the camera NPU only). The teacher engine is built with the official exporter (ONNX opset 17, FP16). Timing is wall clock with CUDA synchronisation over the first 500 positive videos of the Kaggle collision-prediction training set \citekaggle (10~s at 8~Hz, five warm-up videos), one uninterrupted run per cell, dynamic clock governor; p95 is within 3.1\% of the median in every cell. Thor: JetPack R38.4.0, CUDA 13.0, TensorRT 10.14.1, 120~W mode on a 240~W adapter. Orin: JetPack 6.2.1, CUDA 12.6, TensorRT 10.3.0, 50~W mode with the GPU clock cap raised from 816 to 1\,122~MHz. Nano: the same software at 25~W, engines built on the Orin. The ratios compare full 16-frame passes under each module's own power setting, with the teacher at 256~px and the student at 128~px. A TensorRT package with every configuration of Table~\ref{tab:npu} is prepared for the three modules.

\end{document}